\documentclass[11pt,letterpaper]{article}
\usepackage[T1]{fontenc}
\usepackage[utf8]{inputenc}
\usepackage{microtype}
\usepackage{graphicx}
\usepackage{array,booktabs,tabularx}
\usepackage{xcolor}
\usepackage{xurl}
\usepackage{lmodern}
\usepackage[margin=1in,headheight=14pt]{geometry}
\usepackage[skip=5pt plus 1pt,indent=0pt]{parskip}
\usepackage{amsmath,amssymb,amsthm,mathtools}
\usepackage[section]{placeins}
\usepackage[font=small,labelfont=bf,skip=6pt]{caption}
\usepackage[numbers,sort&compress]{natbib}
\definecolor{linkblue}{HTML}{1C5CAB}
\usepackage{hyperref}
\hypersetup{colorlinks=true,allcolors=linkblue}
\usepackage{fancyhdr}
\makeatletter
\renewcommand{\@maketitle}{%
  \begin{center}
    {\LARGE\bfseries\@title\par}
    \ifx\@author\@empty\else\vspace{0.6em}{\large\@author\par}\fi
    \vspace{0.5em}{\small\@date\par}
  \end{center}\vspace{0.3em}}
\makeatother

\newenvironment{paperfigure}
  {\begin{figure}[t]}
  {\end{figure}}

\theoremstyle{plain}
\newtheorem{theorem}{Theorem}
\newtheorem{proposition}[theorem]{Proposition}
\newtheorem{lemma}[theorem]{Lemma}
\newtheorem{corollary}[theorem]{Corollary}
\newtheorem{maintheorem}{Theorem}
\newtheorem{mainproposition}{Proposition}
\theoremstyle{definition}
\newtheorem{definition}[theorem]{Definition}

\newtheorem{example}[theorem]{Example}
\theoremstyle{remark}
\newtheorem{remark}[theorem]{Remark}

\allowdisplaybreaks[1]
\newcommand{\E}{\mathbb E}
\newcommand{\R}{\mathbb R}
\newcommand{\X}{\mathcal X}
\newcommand{\Z}{\mathcal Z}
\newcommand{\F}{\mathcal F}
\newcommand{\KL}{\operatorname{KL}}

\newcommand{\Ihat}{\widehat I}
\newcommand{\Istar}{I_*}
\newcommand{\qhat}{\widehat q}
\newcommand{\rhat}{\widehat r}
\newcommand{\rstar}{r_*}
\newcommand{\Pihat}{\widehat\Pi}
\newcommand{\nustar}{\nu_*}
\newcommand{\Lexp}{\mathcal L_{\exp}}
\newcommand{\Lnce}{\mathcal L_{\mathrm{NCE}}}
\newcommand{\Pplus}{P_{+}}
\newcommand{\Pminus}{P_{-}}

\newcommand{\dd}{\mathrm d}
\newcommand{\ip}[2]{\langle #1,#2\rangle}

\hypersetup{pdftitle={Overlap Matching: Learning to Measure Information from Grouped Observations}}

\hypersetup{pdfauthor={Ludvig Bergenstr\aa hle, Serena Yeung-Levy, Emma Lundberg}}
\title{Overlap Matching:\\Learning to Measure Information from Grouped Observations}
\author{Ludvig Bergenstråhle, Serena Yeung-Levy, Emma Lundberg\\[0.3em]
  {\normalsize Stanford University}}
\date{\today}

\begin{document}
\maketitle

\begin{abstract}
\noindent How much do measurements reveal about the object that produced them?
Bayesian experimental design uses the expected KL divergence of the posterior from the prior to select measurements, typically given a likelihood or simulator.
We ask when the information in each set of measurements can be learned from grouping alone, knowing only which measurements come from the same object.
\emph{Overlap matching} fits posterior overlaps to the density ratio of same-object to independent measurement pairs and combines conditionally independent observations by multiplying learned evidence factors.
Bounded groups expose only low-order moments of the population of observation laws.
Distinct populations can agree on these moments yet assign different information to the same measurements, a phenomenon we call \emph{moment aliasing}.
When the moments identify the population, exact fit recovers the posterior over observation laws and information at every group size.
Under regularity conditions, information error at each fixed size vanishes with training regret.
Even without identification, exact fit on training packets of up to $b$ observations gives vanishing error as $b$ grows for packets of size at most $cb$, for any fixed $0<c<2$.
On fixed finite alphabets, this range grows nearly quadratically.
We demonstrate information recovery far beyond the training size in controlled populations and use learned information to guide sequencing allocation in simulated single-cell RNA sequencing.
\end{abstract}

\section{Introduction}\label{sec:intro}

\begin{paperfigure}
\centering
\includegraphics{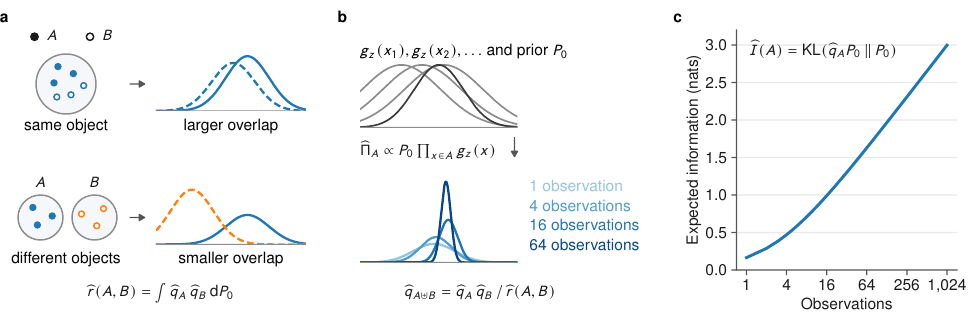}%
\caption{%
  \textbf{Overlap matching.}
  (a) Grouping supplies same-object and independent packet pairs.
  Their density ratio equals the prior-relative overlap of the true posteriors.
  (b) Multiplying learned evidence gives a posterior that sharpens as observations accumulate.
  (c) The posterior-to-prior KL quantifies information.
}
\label{fig:schematic}
\end{paperfigure}

Empirical sciences study the properties of objects through measurements.
For example, in biology, the state of a cell can be learned by sequencing its molecules or, hierarchically, the state of a tissue from samples of its cells.
Some objects are resolved by a handful of measurements while others remain ambiguous after many thousands.
Knowing how much has been learned helps decide which measurements to prioritize next.
Bayesian information gain provides an answer to this problem but assumes a specified likelihood \citep{lindley1956,rainforth2024}, and likelihood-free variants still require a simulator of the measurement process \citep{kleinegesse2020,ivanova2021}.
For complex data, often neither is available.
Here, we ask whether information can instead be learned from knowing only which observations come from the same object.

We introduce \emph{overlap matching}, which learns posterior representations from grouping alone, without state labels or a supplied likelihood (Figure~\ref{fig:schematic}).
The overlap of two true posteriors, relative to the prior, equals the density ratio of same-object to independent sample pairs.
This identity also underlies likelihood-ratio scoring with meta-embeddings in speaker recognition \citep{brummer2018}.
We fit learned overlaps to this ratio with proper density-ratio losses.
When samples are \emph{packets} consisting of a number of conditionally independent observations, Bayes' theorem prescribes a factorized evidence formulation.
Thus, we adopt an \emph{evidence monoid}, where a learned encoder maps each observation to an evidence factor, which can be merged in any order.

Correct overlaps need not imply correct information.
Bounded groups expose only low-order moments of the population of observation laws.
We prove that a population with a density component on a nontrivial finite-dimensional affine family has an alias with different information.
We call this ambiguity \emph{moment aliasing} (Section~\ref{sec:aliasing}).
No method can distinguish such populations from grouping alone.

Overlap matching provides two recovery regimes (Section~\ref{sec:theory}).
First, when the exposed moments identify the population, exact fit recovers posteriors over observation laws and information at every packet size.
When distinct states have distinct observation laws, the state posterior is recovered up to a measure-preserving map.
A completeness condition makes packets of two observations per side sufficient (Section~\ref{sec:identification}).
Moreover, under certain regularity conditions, the information error vanishes at every fixed size as training regret tends to zero.
Second, without identification, approximating the information functional by exposed moments gives vanishing error at exact fit as training packets grow, up to nearly twice their size (Section~\ref{sec:no-identification}).
On finite alphabets, recovery extends almost quadratically beyond the training size.
These results make grouping part of experimental design.
For a target packet size, our bounds show how increasing the training packet size can reduce the worst-case information error at exact fit.

With supplied circular geometry, training on packets of at most two observations gives 0.5\% information error at 16,384 observations (Section~\ref{sec:controlled}).
Generic neural evidence trained on packets of at most 64 observations gives 1.3\% error at size 2,048.
On a simulator fitted to human colon cells, overlap matching recovers cell type better than PCA when measurements are sparse: 61\% versus 47\% same-type neighbors at 16 molecules.
Reported information ranks cells of equal depth with correlations of 0.87--0.94 to ground truth and guides sequencing allocation (Section~\ref{sec:rnaseq}).

Our contributions are threefold.
First, we characterize when grouping determines information.
In particular, moment aliasing may prevent information recovery from bounded groups.
We establish recovery under identification and, without identification, through growing groups, with bounds on the information error.
These results depend on a learner only through calibration and population moments.
Second, we introduce overlap matching, which fits posterior overlaps to the grouping density ratio and composes conditionally independent evidence.
We study Bregman density-ratio losses, including a negative-free exponential loss, as well as InfoNCE anchored by empty packets.
Third, we demonstrate information recovery far beyond the training size in controlled populations and likelihood-free, information-guided sequencing allocation in simulated single-cell RNA sequencing.

\section{Overlap matching}\label{sec:method}

Assume each object has a hidden state $\Theta$ and that a measurement $X$ is drawn from its observation law $P_\Theta$ according to the generative process
\[
 \Theta\sim\Pi,\qquad X\mid\Theta=\theta\sim P_\theta.
\]
Training observes the measurement values and which measurements come from the same object, but neither the states nor $P_\theta$.
Let $M=\int P_\theta\,\Pi(\dd\theta)$ be the observation marginal and $q_x=\dd\Pi(\cdot\mid x)/\dd\Pi$ the true posterior density relative to the prior.

\paragraph{Overlap matching.}
Let $\Pplus$ be the law of two observations drawn independently conditional on the same state, and $\Pminus=M\otimes M$ the law of observations from independent objects.
Conditional independence gives (Lemma~\ref{lem:overlap})
\begin{equation}\label{eq:ratio}
 \rstar(x,x')=\frac{\dd\Pplus}{\dd\Pminus}(x,x')=\int q_x\,q_{x'}\,\dd\Pi,
\end{equation}
so the density ratio of same-object to independent pairs equals the overlap of their true posteriors, relative to the prior.
By the Neyman--Pearson lemma, thresholding this ratio gives the most powerful test at a fixed false-positive rate.
Grouping therefore supplies a target for posterior overlaps even though the posteriors themselves are unknown.

We learn an encoder that maps each observation $x$ to a posterior $\Pihat_x=\qhat_xP_0$ on a latent space $\Z$ with fixed prior $P_0$.
Its density $\qhat_x$ is positive and integrates to one.
The learned overlap is $\rhat(x,x')=\int\qhat_x\qhat_{x'}\,\dd P_0$, a probability product kernel \citep{jebara2004} that meta-embeddings use to score speaker-verification trials \citep{brummer2018}.
Overlap matching fits $\rhat$ to $\rstar$ with proper density-ratio losses.
This objective applies to any posterior encoder.

\paragraph{Training and information.}
For a strictly convex generator $\phi$, Bregman density-ratio matching \citep{sugiyama2012,menon2016} minimizes
\begin{equation}\label{eq:objective}
 \begin{aligned}
 \mathcal L_\phi(\rhat)={}&\E_{\Pminus}\bigl[\rhat\,\phi'(\rhat)-\phi(\rhat)\bigr]%
                            -\E_{\Pplus}\bigl[\phi'(\rhat)\bigr].
 \end{aligned}
\end{equation}
Its regret above the minimum is $\E_{\Pminus}B_\phi(\rstar,\rhat)$, which is zero exactly when $\rhat=\rstar$ $\Pminus$-almost surely (Proposition~\ref{prop:bregman}).
Logistic, least-squares, and exponential losses are instances.
For the exponential loss, $\phi(t)=t\log t-t$, Proposition~\ref{prop:pooled} gives
\begin{equation}\label{eq:exp-objective}
 \begin{aligned}
 \Lexp&=-\E_{\Pplus}\log\rhat(X,X')+\|\bar q-1\|^2_{L^2(P_0)}+1,\\
 \bar q&=\E_{X\sim M}\,\qhat_X .
 \end{aligned}
\end{equation}
The first term rewards same-object overlap while the second penalizes deviation of the average posterior from the prior.
Note that, in this case, the loss does not require negative pairs.

The learned posterior represents the object and its uncertainty.
Its KL divergence from the prior reports how much the observation reveals.
We compare this \emph{reported information} with the \emph{true information} under the generative model:
\begin{equation}\label{eq:report}
 \Ihat(x)=\KL(\Pihat_x\,\|\,P_0),\qquad \Istar(x)=\KL(\Pi(\cdot\mid x)\,\|\,\Pi).
\end{equation}
Both are measured in nats.
We compare the reports on the same observation; matching average information alone is insufficient (Section~\ref{sec:aliasing}).

\paragraph{Evidence monoid.}
Now suppose that, conditional on $\Theta=\theta$, an object's observations are drawn independently from $P_\theta$.
We call their collection $A=(x_1,\ldots,x_m)$ a \emph{packet} with size $|A|=m\geq 0$.
Writing $f_\theta=\dd P_\theta/\dd M$, Bayes' theorem gives
\begin{equation}\label{eq:bayes-product}
 \Pi(\dd\theta\mid A)\propto\textstyle\prod_{x\in A}f_\theta(x)\,\Pi(\dd\theta).
\end{equation}
Conditional independence makes log likelihood additive.
We encode this structure by learning a positive \emph{evidence function} $z\mapsto g_z(x)$ for each observation $x$ and build the learned posterior $\Pihat_A=\qhat_AP_0$ from their product:
\begin{equation}\label{eq:posterior}
 \qhat_A(z)=\frac{\prod_{x\in A}g_z(x)}{\int\prod_{x\in A}g_t(x)\,P_0(\dd t)}.
\end{equation}
The overlap identity and training objectives apply to packets as well, with $\rhat(A,B)=\int\qhat_A\qhat_B\,\dd P_0$.
Packets drawn independently conditional on the same state then merge by
\begin{equation}\label{eq:evidence-composition}
 \qhat_{A\uplus B}=\frac{\qhat_A\qhat_B}{\rhat(A,B)},\qquad \qhat_\varnothing=1.
\end{equation}
Here, $A\uplus B$ denotes multiset union, retaining repeated values.
The true posteriors obey the same rule, with normalizer $\rstar(A,B)$.
Normalized multiplication is associative and commutative, with the empty packet as identity; we call this structure an \emph{evidence monoid}.
The same pooling algebra, with the constant function as the empty recording, underlies meta-embeddings \citep{brummer2018draft}.
The ratio fitted from grouping is thus also the normalizer for combining evidence.

\paragraph{Training on packets.}
Here, $\Pplus$ and $\Pminus$ denote the laws of same-object and independent packet pairs, and $\bar q=\E_A\qhat_A$ averages over training packets.
Packet sizes are drawn independently with probabilities $\rho_0,\ldots,\rho_b$, where $b$ is the largest training packet and $\rho_j>0$ for $1\le j\le b$.
Conditional on the shared state $\Theta=\theta$, all observations in a matched packet pair are drawn independently from $P_\theta$.
If the object is a dataset, sampling with replacement from its empirical distribution gives such packets.
If the object is the generating source, disjoint subsets of an i.i.d. record suffice when their indices are selected independently of the observed values.
InfoNCE \citep{oord2018cpc} fits the density ratio $\rstar(A,B)$ up to an anchor-specific scale.
When $\rho_0>0$, empty packets fix this scale because their overlap is one, giving control for any number of negatives (Proposition~\ref{prop:nce}).
The information report also extends to packets; in this case, our target is $E_m=\E_A|\Ihat(A)-\Istar(A)|$ for packets of size $m$. %

Multiplying $g_z(x)$ by a positive function of $x$ leaves every posterior unchanged, so we impose \emph{prior normalization}, $\int g_z(x)P_0(\dd z)=1$.
A separate condition, \emph{calibration}, requires $\int g_z(x)M(\dd x)=1$, making each $g_zM$ an observation law.
Exact overlap fit enforces calibration (Section~\ref{sec:objectives}).
Our experiments use anchored InfoNCE and exponential overlap matching, sometimes with small calibration and smoothness penalties.
Our recovery theory uses product evidence and the losses' control of moment errors.
Section~\ref{sec:controlled} compares this structure with a recurrent posterior encoder.

\paragraph{Parameterizations.}
Any evidence family with computable overlaps can be used.
Both of our parameterizations use $\log g_z(x)=a(x)^\top\Psi(z)$ up to normalization, with $a(x),\Psi(z)\in\R^p$.
Packet coefficients add, $a_A=\sum_{x\in A}a(x)$.
Writing $F(a)=\log\int e^{a^\top\Psi(z)}P_0(\dd z)$, their overlap is
\begin{equation}\label{eq:partition-overlap}
 \log\rhat(A,B)=F(a_A+a_B)-F(a_A)-F(a_B).
\end{equation}
\emph{Spline evidence} learns knot values $a(x)$ for piecewise-linear basis functions in each prior-quantile coordinate $v_j=\Phi(z_j)$, where $\Phi$ is the standard normal distribution function.
The log evidence separates across coordinates, so $F$ is computed exactly from one-dimensional interval integrals.
\emph{Joint neural evidence} learns both maps and computes $F$ by deterministic quadrature on a low-dimensional $\Z$.
Both integrate without posterior sampling.
Other evidence families may use other integration methods.

\section{Recovering information from grouping}\label{sec:theory}

We first show how grouped observations can leave the population of observation laws ambiguous (Section~\ref{sec:aliasing}).
We then study information recovery from fixed groups under identification (Section~\ref{sec:identification}) and from growing groups without identification (Section~\ref{sec:no-identification}).

In the following treatment, let $\nustar$ and $\nu$ be the laws of the true and learned observation densities, $f_\Theta$ and $g_Z$, relative to the marginal $M$.
We first consider calibrated evidence, with both true and learned densities bounded above by $u$.
Write
\[
 T_n(x_1,\ldots,x_n)=\int\prod_i f(x_i)\,\nu(\dd f)
\]
for the moments, with $T_n^*$ and $\widehat T_n$ denoting the true and learned versions.
For packets of sizes $j$ and $k$, $\rhat(A,B)=\widehat T_{j+k}(A,B)/\{\widehat T_j(A)\widehat T_k(B)\}$, and likewise for $\rstar$.
Exact overlap fit on packets of size at most $b$ is equivalent to matching moments through degree $2b$ (Lemma~\ref{lem:exact-fit}).

\subsection{Moment aliasing}\label{sec:aliasing}

\begin{paperfigure}
\centering
\includegraphics{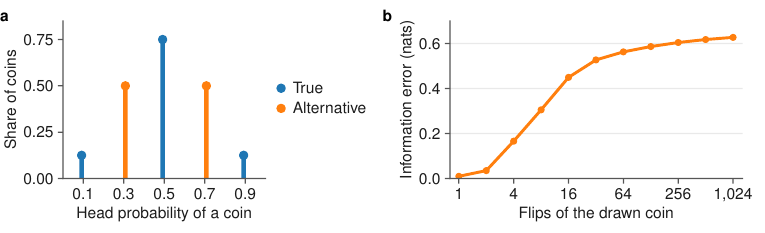}%
\caption{%
\textbf{Moment aliasing.}
(a) Two bags of coins have different head probabilities but generate identical groups of up to three flips.
The alternative bag posterior therefore achieves zero overlap matching regret on pairs of single flips.
(b) Mean absolute information error $E_m$ when using the alternative bag's posterior, evaluated on packets drawn from the true bag.
}
\label{fig:aliasing}
\end{paperfigure}

Matching the exposed moments need not determine information.
Let $\F$ be the compact class of probability densities relative to $M$, bounded above by $u$ and satisfying a common Hölder bound on a compact metric observation space on which $M$ has full support (Appendix~\ref{app:setting}).

\begin{mainproposition}[Moment aliasing; Proposition~\ref{prop:aliasing}]\label{prop:main-aliasing}
Suppose $\nustar$ is a probability law on $\F$ with a density component on a nontrivial finite-dimensional affine family in $\F$.
For every $b$, there is a probability law $\nu\ne\nustar$ on $\F$ with the same moments through degree $2b$, yet $E_m>0$ for every $1\le m\le2b$.
Its calibrated evidence model fits the overlaps exactly.
\end{mainproposition}

We call this ambiguity \emph{moment aliasing}.
No loss, optimizer, or architecture can distinguish populations with identical grouped observations.
Information depends on a likelihood-weighted logarithm that the exposed moments need not determine.
Remark~\ref{rem:aliasing-gap} expresses the ambiguity through polynomial approximation.

The broader condition in Appendix~\ref{app:aliasing} also covers discrete populations, whose ambiguity can disappear as groups grow.
As a concrete example, consider a case of non-identifiable binomial mixtures \citep{teicher1963}:
Given a bag of potentially unfair coins, a coin is drawn at random and flipped independently some number of times.
Assume the true bag has head probabilities 0.1, 0.5, and 0.9 with weights $1/8,3/4,1/8$ and consider an alternative bag with head probabilities 0.3 and 0.7 with equal weights.
The first three moments of their head-probability distributions agree, so every group of at most three flips has the same distribution.
The alternative bag fits pairs of single flips exactly (Proposition~\ref{prop:coins}).
However, its mean absolute information error is 0.0097 nats after one flip and 0.627 after 1,024 (Figure~\ref{fig:aliasing}).
At 1,024 flips, the mean reported and true information are 0.66 and 0.74 nats with large errors on individual packets.
Within the class of head probabilities in $[0.1,0.9]$, two flips per side resolve the ambiguity through the fourth moment.

\subsection{Fixed groups: identification}\label{sec:identification}

The coin bag example illustrates how a fixed group size can determine the population.
We consider true and learned populations on the same density class $\F$.
We call the true population \emph{$b$-identified} if no other law on $\F$ shares its moments through degree $2b$.
Once this ambiguity is removed, overlap matching determines the posterior and its information.

\begin{maintheorem}[Fixed-group recovery; Theorems~\ref{thm:fixed} and~\ref{thm:approx}, Corollary~\ref{cor:map}]\label{thm:main-identification}
Suppose $\nustar$ is a $b$-identified probability law on $\F$.
Exact overlap fit recovers each packet's posterior as a distribution over observation laws and gives exact information at every packet size.
At exact fit, if distinct states have distinct observation laws, a single measure-preserving map carries the learned prior to the true prior and every defined learned posterior to the corresponding true posterior.
For calibrated evidence, convergence to the true moments through degree $2b$ in $L^1$ implies $h=W_2^2(\nustar,\nu)\to0$, where $W_2$ is the $2$-Wasserstein distance on $L^2(M)$.
If the learned densities share a fixed lower bound $\ell>0$, then also $E_m\to0$ for every fixed packet size $m$.
\end{maintheorem}

The approximate information guarantee uses a single coupling of the priors with mean squared density error $h$ in $L^2(M)$.
Let $k$ denote the mean KL divergence between coupled observation laws.
The learned posterior, decoded through this coupling, has expected KL error at most $mk$, and $E_m\to0$ when $m^3k\to0$ (Theorem~\ref{thm:approx}).
The floor gives $k\le h/\ell$, so $m^3h\to0$ suffices also for growing packet sizes (Proposition~\ref{prop:log-tail}).
We note that identification supplies no explicit rate for $h\to0$, and weak signals can make it poorly conditioned.

For fixed packet sizes, the floor can be replaced by a uniform bound on the second moment of $\log(u/g)$ over $g>0$, provided learned evidence vanishes only where its coupled true evidence does (Proposition~\ref{prop:log-tail}).
When neither condition is satisfied, least-squares regret and $h$ can tend to zero while $E_2$ diverges (Proposition~\ref{prop:ls-no-floor}).

A notable sufficient condition for identification is completeness.
This means that linear combinations of density evaluations and constants can approximate any square-integrable function of the observation law.

\begin{mainproposition}[Completeness; Proposition~\ref{prop:complete}]\label{prop:main-complete}
If the constant function and the evaluations $f\mapsto f(x)$, $x\in\X$, span a dense subspace of $L^2(\nustar)$, then $\nustar$ is $2$-identified.
Exact overlap fit between packets of at most two observations per side then gives exact information at every packet size.
\end{mainproposition}

The proof uses second moments to define an isometry and fourth moments to make it preserve products, hence the population law.
Von Mises location families on circles and tori satisfy completeness, including our controlled populations (Example~\ref{ex:vonmises}).
Single-observation packets need not suffice;
for example, the alternative coin bag is complete but aliases the true one.

\subsection{Growing groups: direct information recovery}\label{sec:no-identification}

When identification fails at every fixed group size, information can still be recovered by increasing the maximum training packet size $b$.
In the posterior expectation of log likelihood, each log-density term is multiplied by its density, giving factors $f(x)\log f(x)$.
The function $t\mapsto t\log t$, with $0\log0=0$, admits uniform polynomial approximation on $[0,u]$. %
For a packet of size $m$, replacing this function by a degree-$k$ polynomial leaves $m-1$ other density factors, so only moments through degree $m-1+k$ are needed.

\begin{maintheorem}[Growing-group recovery; Theorem~\ref{thm:no-floor}]\label{thm:main-no-identification}
For densities bounded above by $u$, exact overlap fit on packets of size at most $b$ gives
\[
 E_m\le\frac{m\,u}{(2b-m+1)(2b-m+2)},\qquad m\le2b.
\]
On a finite alphabet of $d$ values, $u$ can be replaced by $d$.
\end{maintheorem}

The Chebyshev expansion of $t\log t$ gives the bound.
The theorem implies that the information error vanishes at any fixed fraction below $2b$ as $b$ grows.

On finite alphabets, the classical Dirichlet--multinomial spectrum shows that sampling suppresses the effect of unmatched higher moments \citep{khare2009}.
For $m>2b\ge d$, matched moments also bound each learned sequence probability below by the true probability raised to $m/(2b-d+1)$.
As a result, recovery extends almost quadratically beyond the training size:

\begin{maintheorem}[Finite alphabets; Theorem~\ref{thm:finite-alphabet}]\label{thm:main-finite}
On a fixed alphabet of $d$ values, suppose the overlap fit on packets of at most $b$ observations is exact.
As $b\to\infty$, $E_m\to0$ along every sequence $m=m(b)$ with $m\log(m+1)=o(b^2)$.
\end{maintheorem}

\subsection{Training regret and calibration}\label{sec:objectives}

Define the \emph{moment error} $\eta_n=\|\widehat T_n-T_n^*\|_{L^1(M^{\otimes n})}$.
For calibrated evidence, $\eta_n/2$ is the total variation distance between the true and learned laws of packets of size $n$.
The losses in Section~\ref{sec:method} control these errors through population regret $\Delta$, without a density floor.
For calibrated evidence, $2\le n\le2b$ and $\rho_{\min}=\min_{1\le j\le b}\rho_j$,
\[
 \begin{aligned}
  \eta_n&\le\frac{2(n-1)}{\rho_{\min}}\sqrt{\Delta}
    &&\text{(exponential)},\\
  \eta_n&\le\frac{n-1}{\rho_{\min}}\sqrt{2\Delta}
    &&\text{(least squares)},\\
  \eta_n&=O\!\left((n-1)u^{b/2}
    \left(\frac{\Delta}{\rho_{\min}^2}\right)^{1/4}\right)
    &&\text{(logistic)}.
 \end{aligned}
\]
Anchored InfoNCE has the logistic bound with $\Delta$ replaced by $\varepsilon/\rho_0$, where $\varepsilon$ is its regret, for any number of negatives (Corollary~\ref{cor:moment-bridge}).
The proof weights overlap error by the smaller of the true and learned packet probabilities, avoiding a bound on overlaps.
For a $b$-identified population and a fixed training packet-size law, vanishing training regret therefore gives the moment convergence required by Theorem~\ref{thm:main-identification}.

Overlap matching also controls calibration error.
Let $c(z)=\int g_z\,\dd M$ and $D_b^2=\E_{\Pminus}(\rhat-\rstar)^2$.
For prior-normalized evidence, the calibration defect satisfies
\[
 v=\int(c-1)^2\,\dd P_0\le\frac{D_b}{\rho_1}
\]
(Proposition~\ref{prop:calibration}).
Thus vanishing overlap error gives vanishing calibration defect, and exact fit enforces calibration.
Appendix~\ref{app:raw-budget} extends the information-error bounds to uncalibrated evidence, with additional calibration terms involving the mass moments $\int c^m\,\dd P_0$.
These bounds apply to the information reported by the learned posterior relative to its original prior.

\section{Controlled studies}\label{sec:controlled}

\begin{paperfigure}
\centering
\includegraphics{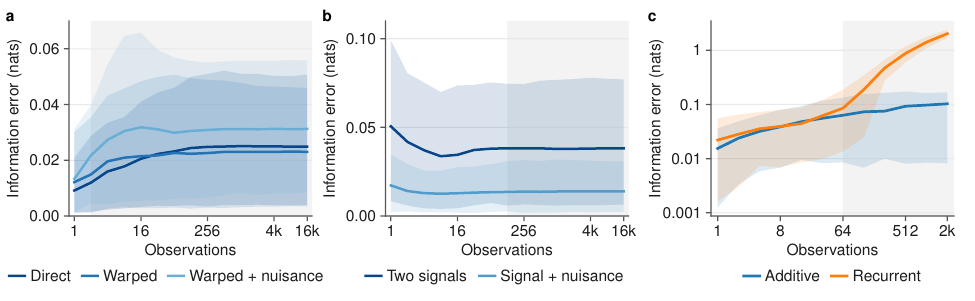}%
\caption{%
  \textbf{Information recovery in controlled populations.}
  Curves show mean absolute information error, with ribbons spanning the 10th--90th percentiles across packets.
  Gray shading marks sizes beyond training.
  (a)~One circular state observed directly, through a smooth warp, or through a warp mixed with two irrelevant coordinates.
  (b)~Two circular states, both informative or one with no effect on observations.
  Models in a and b receive the circular latent geometry.
  (c)~Generic neural evidence, comparing an evidence monoid encoder (Additive) to a Mamba encoder (Recurrent), both trained with the same exponential overlap objective.
  Two circular states; each observation includes a quality value controlling its noise concentration.
  Curves show terminal models.
}
\label{fig:controlled}
\end{paperfigure}

We study fixed-group recovery (Section~\ref{sec:identification}) using circular states with von Mises observations.
These populations satisfy completeness, so exact overlap fit with at most two observations per side determines information at every packet size (Example~\ref{ex:vonmises}).
True information is exactly computable, allowing us to test accuracy and extrapolation under finite training. %
Appendix~\ref{app:controlled} gives protocols and selection details.

\paragraph{Packet extrapolation.}
We train evidence for one circular state with anchored InfoNCE on packets of zero, one, or two observations.
Given circular latent geometry, it learns the observation-to-evidence map.
At 16,384 observations, over 8,000 times the largest training packet, its mean information error is 0.025 nats, or 0.5\% of the true 5.44 nats (Figure~\ref{fig:controlled}a).
Under the asymptotic approximation $I \approx \tfrac12\log(mJ)+C$, this error is comparable to a 5\% change in per-observation Fisher information $J$.
An unknown smooth warp and two irrelevant mixed coordinates give similar errors of 0.023 and 0.031 nats.

\paragraph{Variation with no observational effect.}
For two circular states, we train on packets of at most 128 observations.
At 16,384 observations, the information error is 0.038 nats when both states are informative, against true information of 10.9 nats (Figure~\ref{fig:controlled}b).
When one state has no observational effect, held-out objective selection over active coordinate subsets switches that coordinate off, giving 0.014 nats error.
Both models receive circular geometry and a factorized latent space.

\paragraph{Generic evidence and composition.}
We examine extrapolation under the evidence monoid, learning both feature maps from scratch.
In a population with two circular latent coordinates and varying measurement noise (\emph{quality}), each observation includes both noisy angles and a value setting their von Mises concentration.
Packets of equal size can therefore carry different information.
Exponential overlap matching on packets of at most 64 gives 1.3\% information error at 2,048 observations for the model selected by held-out loss: 0.116 nats against the true 9.0 nats (Table~\ref{tab:composition}).
Terminal error is 0.103 nats (Figure~\ref{fig:controlled}c).
With one weakly informative coordinate (\emph{weak}), selected and terminal errors are 0.320 and 0.292 nats at 16,384 observations, again 32 times the training size.

A recurrent Mamba posterior encoder \citep{gu2023mamba} uses the same objective and data without enforcing the monoid law~\eqref{eq:evidence-composition}.
It fits short packets comparably but reaches 2.023 nats of error at 2,048 observations (Appendix~\ref{app:recurrent-comparison}).
This comparison supports enforcing the evidence monoid law to improve extrapolation to larger packets.

\paragraph{Training design.}
\emph{Prefix supervision} averages the overlap loss over all initial segments of one packet, with the other packet's length sampled.
At equal update counts, this improves long-packet information accuracy on quality for InfoNCE and exponential matching, but not on weak.
Across two training sets and two initializations each, InfoNCE accuracy also depends strongly on the distribution of training packet sizes (Appendix~\ref{app:controlled-support}).

\section{Application: single-cell RNA sequencing}\label{sec:rnaseq}

\begin{paperfigure}
\centering
\includegraphics{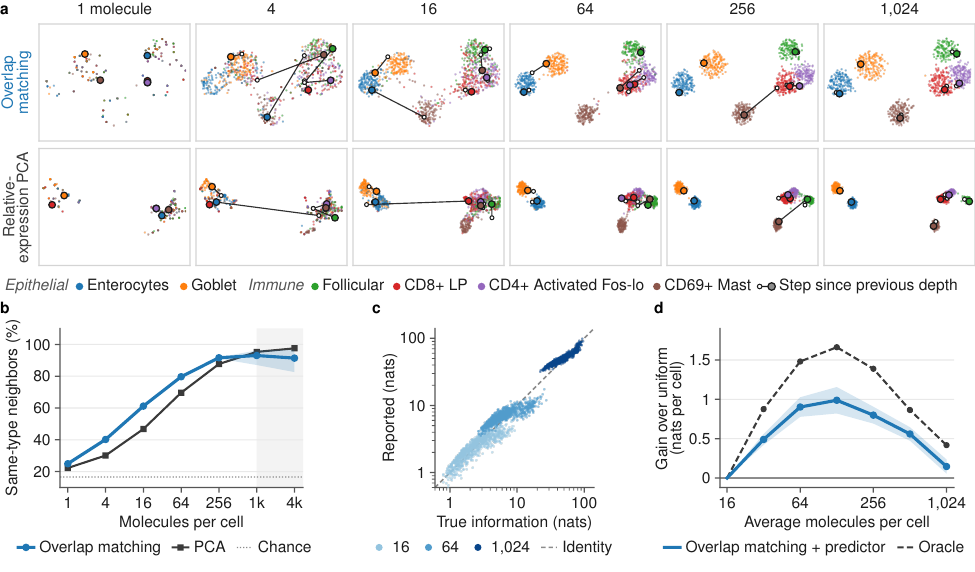}%
\caption{%
\textbf{Overlap matching on simulated single-cell RNA-seq.}
(a) UMAP embeddings from learned log-overlaps (top) and relative-expression PCA (bottom), fitted jointly across the six displayed depths.
Lines show how one random cell per type moves between consecutive depths.
(b) Same-type fraction among 15 nearest neighbors at each depth, before UMAP projection.
Ribbons show min and max over three encoders; shaded region indicates depths beyond training.
(c) Reported versus true information for every cell at 16, 64, and 1,024 molecules, using one of the three independently trained encoders.
(d) True information gained over uniform sequencing at equal average depth.
Each next molecule goes to the cell with the largest expected information increment, estimated by overlap matching with a learned predictor or computed exactly by the greedy oracle.
Ribbons show paired 95\% intervals over 32 cohorts.
}
\label{fig:rnaseq}
\end{paperfigure}

We next study recovery without identification (Section~\ref{sec:no-identification}).
Our RNA-seq simulator, described below, has a continuous population of expression profiles, which remains aliased at every fixed group size among unrestricted distributions over profiles (Proposition~\ref{prop:main-aliasing}).
We use the growing-group bounds to separate the ambiguity remaining under exact fit from errors in the trained models.
Appendix~\ref{app:rnaseq} provides full details.

\paragraph{RNA-seq simulator.}
To make true information quantifiable, we simulate cells from a Dirichlet--multinomial mixture fitted to 1,500 human colon cells of six annotated types \citep{smillie2019}.
We construct a 96-gene panel based on abundance and cell type enrichment and pool the remaining genes into a 97th observation category.
We draw each cell's type uniformly, sample its expression profile from the corresponding Dirichlet distribution, and draw mRNA molecules independently from that profile.

\paragraph{Training.}
We train a 128-dimensional spline evidence encoder with anchored InfoNCE on packets of up to 1,024 molecules for 200,000 updates with three seeds.
Checkpoints are selected by held-out training loss.
Evaluation follows the same 1,024 cells at nested depths.

\paragraph{Overlap-based representations.}
We use the learned density ratio as a similarity kernel to construct a neighborhood graph of the evaluation cells (Figure~\ref{fig:rnaseq}a).
Compared to PCA on relative expression, overlap-based neighborhoods better preserve cell type at low molecule counts.
For example, at 16 molecules, an average of 61\% of each cell's 15 nearest neighbors under the learned overlap share its type, versus 47\% for relative-expression PCA and 16.7\% by chance (Figure~\ref{fig:rnaseq}b).
However, PCA catches up in the high-molecule regime;
same-type fractions are 93\% versus 95\% at 1,024 molecules, and 91\% versus 98\% beyond the training depth at 4,096 molecules.

\paragraph{Information per cell.}
Reported information tracks true information across two orders of magnitude, while underestimating the spread between cells at a given depth.
For the encoder shown in Figure~\ref{fig:rnaseq}c, per-cell error at 16--1,024 molecules is 12--27\% of mean true information.
Within these depths, rank correlations average 0.87--0.94 over the three encoders.
Beyond training depth at 4,096 molecules, the mean information is overstated by 12\%.

We evaluate the quantitative version of Theorem~\ref{thm:main-finite} (Theorem~\ref{thm:finite-alphabet}) at $b=1{,}024$ and $d=97$.
Exact overlap fit would limit average per-cell error to 0.0004, 0.002, 0.05, and 0.8 nats at 16, 64, 1,024, and 4,096 molecules, respectively.
These bounds are at most 1\% of observed errors through 1,024 molecules and 8\% at 4,096.
Closing the gap to this exact-fit limit may require a richer evidence family as well as tighter optimization.

\paragraph{Information-guided experimental design.}
We use the reported information to choose which cell to sequence next \citep{lindley1956,rainforth2024}.
Each cohort starts with 32 cells at 16 molecules.
A separate network trained on packets of up to 4,096 molecules predicts the next molecule from each frozen posterior.
We sequence the cell with the largest expected information increment and compare true information at equal cohort budgets.
Across budgets, this policy gains 0.15--0.99 nats per cell over uniform sequencing, capturing 35--65\% of a greedy oracle's gain (Figure~\ref{fig:rnaseq}d), suggesting the learned posteriors may serve as a basis for adaptive sequencing.

\section{Related work}\label{sec:related}

\paragraph{Meta-embeddings.}
Overlap matching builds most directly on meta-embeddings for speaker recognition \citep{brummer2018,brummer2018draft}.
Meta-embeddings represent each recording by a likelihood function of a hidden identity variable and pool recordings by multiplication, with the constant function as identity.
The trial likelihood ratio is the prior-weighted inner product of the two pooled likelihood functions, each normalized to integrate to one under the prior.
The accompanying draft also relates log-likelihood ratios to prior-to-posterior KL divergences and proposes proper scoring rules over speaker partitions \citep{brummer2018draft}.
In practice, Gaussian meta-embeddings derived from PLDA were trained with class-balanced binary cross-entropy on pairs of single recordings \citep{brummer2018}, the logistic instance of~\eqref{eq:objective} with $b=1$.
We extend training to packets and nonparametric evidence families using Bregman density-ratio objectives \citep{sugiyama2012,menon2016}, including a negative-free exponential loss.
With empty packets sampled with probability $\rho_0>0$, we show that logistic regret is at most the anchored InfoNCE regret divided by $\rho_0$ (Proposition~\ref{prop:nce}).
Importantly, our results show when the learned posterior recovers the true information gain.
Because our aliasing and recovery results depend on a learner only through calibration and its population moments, they also apply more broadly.
For example, pairs of single observations, as used to train meta-embeddings in \citet{brummer2018}, can leave information aliased.

\paragraph{Learning posteriors from grouping.}
\citet{kirchhof2023} recover posteriors of a spherical model up to rotation from single-observation pairs, using von Mises--Fisher encoders and Monte Carlo InfoNCE.
Recognition-parametrised models divide recognition factors by their empirical marginal mixture and fit fixed-size groups by variational expectation--maximization \citep{walker2023rpm}; \citet{aitchison2024rpm} connect this formulation to InfoNCE.
Products of experts and Bayesian context aggregation also combine evidence multiplicatively, but train with reconstruction or supervised predictive objectives \citep{wu2018poe,volpp2021}.
Simulation-based ratio and score estimators compose evidence across conditionally independent observations but require simulated parameter--observation pairs \citep{hermans2020,geffner2023}.
Contrastive learning can identify latent factors up to simple transformations under generative assumptions \citep{hyvarinen2016,zimmermann2021,vonkugelgen2021}.
The InfoNCE lower bound on mutual information between views is capped at the logarithm of the candidate count \citep{oord2018cpc,poole2019,mcallester2020}.
We instead target each packet's posterior-to-prior KL, computed from the learned posterior, which our growing-group results recover even when no finite group size identifies the population.

\paragraph{Grouped mixtures.}
Packets of conditionally independent observations follow a nonparametric mixture of product laws, whose identification depends on group size \citep{rabani2014,vandermeulen2024}.
Four observations per group determine a linearly independent finite mixture among all finite mixtures \citep{vandermeulen2019}.
Our completeness condition generalizes linear independence to $L^2(\nustar)$, extending four-observation identification to nonfinite populations through pairs of size two.
For continuous populations that remain unidentified at every fixed group size, growing training packets still recover the information functional.

\paragraph{Experimental design.}
Bayesian experimental design selects measurements by their expected posterior-to-prior KL divergence under a known observation model \citep{lindley1956,rainforth2024}.
Likelihood-free variants estimate this quantity from a simulator of the measurement process \citep{kleinegesse2020,ivanova2021}.
Overlap matching learns from grouped observations without a supplied likelihood or simulator.
Our theory relates the training packet size to the range of packet sizes over which we can bound information error at exact fit.

\section{Discussion}\label{sec:discussion}

Our results separate information recovery from identification of the generating population.
At exact fit, increasing group size can make information accurate even when no finite group size identifies the population.
Different models can therefore become increasingly consistent about how much has been learned while remaining distinguishable as explanations of the data.
This suggests that useful quantitative inference may require less than a uniquely determined observation model.

Grouping is consequently part of experimental design.
Larger groups expose additional population moments and change what the observations can determine.
Moment aliasing explains why low training loss, calibration, and held-out evaluation at the same group sizes cannot by themselves certify information accuracy.
Larger evaluation groups or additional observation types can probe ambiguities left by the training design.
In our single-cell simulator, the information ambiguity permitted at exact fit is much smaller than the observed errors, revealing a substantial gap between what the supervision determines and what the fitted models recover.

Product evidence connects inference across observation counts through a common update rule.
The conditional-independence assumption specifies how each observation contributes, allowing learning from short packets to constrain behavior on much longer ones.
The recurrent comparison illustrates how fitting short-packet overlaps and accumulating evidence correctly can come apart.
Long packets can nevertheless amplify errors in the learned factors, making stability across packet sizes an important empirical question.

Information also provides a way to assess the complementarity of measurements.
For packets $A$ and $B$ that are conditionally independent given the state,
\[
\E_{\Pplus}\bigl[\Istar(A)+\Istar(B)-\Istar(A\uplus B)\bigr]
=\E_{\Pplus}\log\rstar(A,B)=I(A;B).
\]
Thus the difference between their separate and joint information is, on average, exactly the information they share.
A related pointwise identity writes the log-likelihood ratio as a difference of prior-to-posterior KL divergences \citep{brummer2018draft}.
The value of an additional measurement depends on what has already been observed \citep{lindley1956,rainforth2024}.
Our simulated sequencing study combines learned information with prediction of future observations to allocate measurements.
Joint packets containing assay labels, collected under a specified sampling design, could extend this approach to selecting complementary assays by their expected additional information per unit cost.

\section*{Acknowledgments}
\noindent This work was supported by the Knut and Alice Wallenberg Foundation.

\bibliographystyle{unsrtnat}
\bibliography{references}

\begin{thebibliography}{36}
\providecommand{\natexlab}[1]{#1}
\providecommand{\url}[1]{\texttt{#1}}
\expandafter\ifx\csname urlstyle\endcsname\relax
  \providecommand{\doi}[1]{doi: #1}\else
  \providecommand{\doi}{doi: \begingroup \urlstyle{rm}\Url}\fi

\bibitem[Lindley(1956)]{lindley1956}
Dennis~V. Lindley.
\newblock On a measure of the information provided by an experiment.
\newblock \emph{The Annals of Mathematical Statistics}, 27\penalty0
  (4):\penalty0 986--1005, 1956.
\newblock \doi{10.1214/aoms/1177728069}.

\bibitem[Rainforth et~al.(2024)Rainforth, Foster, Ivanova, and
  Bickford~Smith]{rainforth2024}
Tom Rainforth, Adam Foster, Desi~R. Ivanova, and Freddie Bickford~Smith.
\newblock Modern {B}ayesian experimental design.
\newblock \emph{Statistical Science}, 39\penalty0 (1):\penalty0 100--114, 2024.
\newblock \doi{10.1214/23-STS915}.

\bibitem[Kleinegesse and Gutmann(2020)]{kleinegesse2020}
Steven Kleinegesse and Michael~U. Gutmann.
\newblock Bayesian experimental design for implicit models by mutual
  information neural estimation.
\newblock In \emph{Proceedings of the 37th International Conference on Machine
  Learning}, volume 119 of \emph{Proceedings of Machine Learning Research},
  2020.
\newblock URL \url{https://arxiv.org/abs/2002.08129}.

\bibitem[Ivanova et~al.(2021)Ivanova, Foster, Kleinegesse, Gutmann, and
  Rainforth]{ivanova2021}
Desi~R. Ivanova, Adam Foster, Steven Kleinegesse, Michael~U. Gutmann, and Tom
  Rainforth.
\newblock Implicit deep adaptive design: Policy-based experimental design
  without likelihoods.
\newblock In \emph{Advances in Neural Information Processing Systems},
  volume~34, 2021.
\newblock URL \url{https://arxiv.org/abs/2111.02329}.

\bibitem[Br{\"u}mmer et~al.(2018{\natexlab{a}})Br{\"u}mmer, Silnova, Burget,
  and Stafylakis]{brummer2018}
Niko Br{\"u}mmer, Anna Silnova, Luk{\'a}{\v{s}} Burget, and Themos Stafylakis.
\newblock Gaussian meta-embeddings for efficient scoring of a heavy-tailed
  {PLDA} model.
\newblock In \emph{Proceedings of Odyssey 2018: The Speaker and Language
  Recognition Workshop}, pages 349--356, 2018{\natexlab{a}}.
\newblock URL \url{https://arxiv.org/abs/1802.09777}.

\bibitem[Jebara et~al.(2004)Jebara, Kondor, and Howard]{jebara2004}
Tony Jebara, Risi Kondor, and Andrew Howard.
\newblock Probability product kernels.
\newblock \emph{Journal of Machine Learning Research}, 5:\penalty0 819--844,
  2004.

\bibitem[Sugiyama et~al.(2012)Sugiyama, Suzuki, and Kanamori]{sugiyama2012}
Masashi Sugiyama, Taiji Suzuki, and Takafumi Kanamori.
\newblock Density-ratio matching under the {Bregman} divergence: A unified
  framework of density-ratio estimation.
\newblock \emph{Annals of the Institute of Statistical Mathematics},
  64\penalty0 (5):\penalty0 1009--1044, 2012.
\newblock \doi{10.1007/s10463-011-0343-8}.

\bibitem[Menon and Ong(2016)]{menon2016}
Aditya Menon and Cheng~Soon Ong.
\newblock Linking losses for density ratio and class-probability estimation.
\newblock In \emph{Proceedings of the 33rd International Conference on Machine
  Learning}, volume~48 of \emph{Proceedings of Machine Learning Research},
  pages 304--313, 2016.
\newblock URL \url{https://proceedings.mlr.press/v48/menon16.html}.

\bibitem[Br{\"u}mmer et~al.(2018{\natexlab{b}})Br{\"u}mmer, Burget, Garcia,
  Plchot, Rohdin, Romero, Snyder, Stafylakis, Swart, and
  Villalba]{brummer2018draft}
Niko Br{\"u}mmer, Luk{\'a}{\v{s}} Burget, Paola Garcia, Old{\v{r}}ich Plchot,
  Johan Rohdin, Daniel Romero, David Snyder, Themos Stafylakis, Albert Swart,
  and Jes{\'u}s Villalba.
\newblock Meta-embeddings: A probabilistic generalization of embeddings in
  machine learning.
\newblock Unpublished draft, JHU HLTCOE 2017 SCALE Workshop,
  2018{\natexlab{b}}.
\newblock URL \url{https://github.com/bsxfan/meta-embeddings}.

\bibitem[van~den Oord et~al.(2018)van~den Oord, Li, and Vinyals]{oord2018cpc}
Aaron van~den Oord, Yazhe Li, and Oriol Vinyals.
\newblock Representation learning with contrastive predictive coding.
\newblock \emph{arXiv:1807.03748}, 2018.
\newblock URL \url{https://arxiv.org/abs/1807.03748}.

\bibitem[Teicher(1963)]{teicher1963}
Henry Teicher.
\newblock Identifiability of finite mixtures.
\newblock \emph{The Annals of Mathematical Statistics}, 34\penalty0
  (4):\penalty0 1265--1269, 1963.
\newblock \doi{10.1214/aoms/1177703862}.

\bibitem[Khare and Zhou(2009)]{khare2009}
Kshitij Khare and Hua Zhou.
\newblock Rates of convergence of some multivariate {Markov} chains with
  polynomial eigenfunctions.
\newblock \emph{The Annals of Applied Probability}, 19\penalty0 (2):\penalty0
  737--777, 2009.
\newblock \doi{10.1214/08-AAP562}.
\newblock URL \url{https://arxiv.org/abs/0906.4242}.

\bibitem[Gu and Dao(2023)]{gu2023mamba}
Albert Gu and Tri Dao.
\newblock Mamba: Linear-time sequence modeling with selective state spaces,
  2023.
\newblock URL \url{https://arxiv.org/abs/2312.00752}.

\bibitem[Smillie et~al.(2019)Smillie, Biton, Ordovas-Montanes, Sullivan,
  Burgin, Graham, et~al.]{smillie2019}
Christopher~S. Smillie, Moshe Biton, Jose Ordovas-Montanes, Keri~M. Sullivan,
  Grace Burgin, Daniel~B. Graham, et~al.
\newblock Intra- and inter-cellular rewiring of the human colon during
  ulcerative colitis.
\newblock \emph{Cell}, 178\penalty0 (3):\penalty0 714--730.e22, 2019.
\newblock \doi{10.1016/j.cell.2019.06.029}.
\newblock URL \url{https://doi.org/10.1016/j.cell.2019.06.029}.

\bibitem[Kirchhof et~al.(2023)Kirchhof, Kasneci, and Oh]{kirchhof2023}
Michael Kirchhof, Enkelejda Kasneci, and Seong~Joon Oh.
\newblock Probabilistic contrastive learning recovers the correct aleatoric
  uncertainty of ambiguous inputs.
\newblock In \emph{Proceedings of the 40th International Conference on Machine
  Learning}, volume 202 of \emph{Proceedings of Machine Learning Research},
  pages 17085--17104, 2023.
\newblock URL \url{https://proceedings.mlr.press/v202/kirchhof23a.html}.

\bibitem[Walker et~al.(2023)Walker, Soulat, Yu, and Sahani]{walker2023rpm}
William~I. Walker, Hugo Soulat, Changmin Yu, and Maneesh Sahani.
\newblock Unsupervised representation learning with recognition-parametrised
  probabilistic models.
\newblock In \emph{Proceedings of the 26th International Conference on
  Artificial Intelligence and Statistics}, volume 206 of \emph{Proceedings of
  Machine Learning Research}, pages 4209--4230, 2023.
\newblock URL \url{https://proceedings.mlr.press/v206/walker23a.html}.

\bibitem[Aitchison and Ganev(2024)]{aitchison2024rpm}
Laurence Aitchison and Stoil~Krasimirov Ganev.
\newblock {InfoNCE} is variational inference in a recognition parameterised
  model.
\newblock \emph{Transactions on Machine Learning Research}, 2024.
\newblock URL \url{https://openreview.net/forum?id=chbRsWwjax}.

\bibitem[Wu and Goodman(2018)]{wu2018poe}
Mike Wu and Noah Goodman.
\newblock Multimodal generative models for scalable weakly-supervised learning.
\newblock In \emph{Advances in Neural Information Processing Systems},
  volume~31, 2018.

\bibitem[Volpp et~al.(2021)Volpp, Fl{\"u}renbrock, Grossberger, Daniel, and
  Neumann]{volpp2021}
Michael Volpp, Fabian Fl{\"u}renbrock, Lukas Grossberger, Christian Daniel, and
  Gerhard Neumann.
\newblock Bayesian context aggregation for neural processes.
\newblock In \emph{International Conference on Learning Representations}, 2021.

\bibitem[Hermans et~al.(2020)Hermans, Begy, and Louppe]{hermans2020}
Joeri Hermans, Volodimir Begy, and Gilles Louppe.
\newblock Likelihood-free {MCMC} with amortized approximate ratio estimators.
\newblock In \emph{Proceedings of the 37th International Conference on Machine
  Learning}, volume 119 of \emph{Proceedings of Machine Learning Research},
  pages 4239--4248, 2020.
\newblock URL \url{https://proceedings.mlr.press/v119/hermans20a.html}.

\bibitem[Geffner et~al.(2023)Geffner, Papamakarios, and Mnih]{geffner2023}
Tomas Geffner, George Papamakarios, and Andriy Mnih.
\newblock Compositional score modeling for simulation-based inference.
\newblock In \emph{Proceedings of the 40th International Conference on Machine
  Learning}, volume 202 of \emph{Proceedings of Machine Learning Research},
  2023.

\bibitem[Hyv{\"a}rinen and Morioka(2016)]{hyvarinen2016}
Aapo Hyv{\"a}rinen and Hiroshi Morioka.
\newblock Unsupervised feature extraction by time-contrastive learning and
  nonlinear {ICA}.
\newblock In \emph{Advances in Neural Information Processing Systems},
  volume~29, 2016.

\bibitem[Zimmermann et~al.(2021)Zimmermann, Sharma, Schneider, Bethge, and
  Brendel]{zimmermann2021}
Roland~S. Zimmermann, Yash Sharma, Steffen Schneider, Matthias Bethge, and
  Wieland Brendel.
\newblock Contrastive learning inverts the data generating process.
\newblock In \emph{Proceedings of the 38th International Conference on Machine
  Learning}, volume 139 of \emph{Proceedings of Machine Learning Research},
  2021.

\bibitem[von K{\"u}gelgen et~al.(2021)von K{\"u}gelgen, Sharma, Gresele,
  Brendel, Sch{\"o}lkopf, Besserve, and Locatello]{vonkugelgen2021}
Julius von K{\"u}gelgen, Yash Sharma, Luigi Gresele, Wieland Brendel, Bernhard
  Sch{\"o}lkopf, Michel Besserve, and Francesco Locatello.
\newblock Self-supervised learning with data augmentations provably isolates
  content from style.
\newblock In \emph{Advances in Neural Information Processing Systems},
  volume~34, 2021.

\bibitem[Poole et~al.(2019)Poole, Ozair, van~den Oord, Alemi, and
  Tucker]{poole2019}
Ben Poole, Sherjil Ozair, Aaron van~den Oord, Alex Alemi, and George Tucker.
\newblock On variational bounds of mutual information.
\newblock In \emph{Proceedings of the 36th International Conference on Machine
  Learning}, volume~97 of \emph{Proceedings of Machine Learning Research},
  pages 5171--5180, 2019.
\newblock URL \url{https://proceedings.mlr.press/v97/poole19a.html}.

\bibitem[McAllester and Stratos(2020)]{mcallester2020}
David McAllester and Karl Stratos.
\newblock Formal limitations on the measurement of mutual information.
\newblock In \emph{Proceedings of the Twenty Third International Conference on
  Artificial Intelligence and Statistics}, volume 108 of \emph{Proceedings of
  Machine Learning Research}, pages 875--884, 2020.
\newblock URL \url{https://proceedings.mlr.press/v108/mcallester20a.html}.

\bibitem[Rabani et~al.(2014)Rabani, Schulman, and Swamy]{rabani2014}
Yuval Rabani, Leonard~J. Schulman, and Chaitanya Swamy.
\newblock Learning mixtures of arbitrary distributions over large discrete
  domains.
\newblock In \emph{Proceedings of the 5th Conference on Innovations in
  Theoretical Computer Science}, pages 207--224, 2014.
\newblock \doi{10.1145/2554797.2554818}.

\bibitem[Vandermeulen and Saitenmacher(2022)]{vandermeulen2024}
Robert~A. Vandermeulen and Ren{\'e} Saitenmacher.
\newblock Generalized identifiability bounds for mixture models with grouped
  samples.
\newblock \emph{arXiv:2207.11164}, 2022.
\newblock URL \url{https://arxiv.org/abs/2207.11164}.

\bibitem[Vandermeulen and Scott(2019)]{vandermeulen2019}
Robert~A. Vandermeulen and Clayton~D. Scott.
\newblock An operator theoretic approach to nonparametric mixture models.
\newblock \emph{The Annals of Statistics}, 47\penalty0 (5):\penalty0
  2704--2733, 2019.
\newblock \doi{10.1214/18-AOS1762}.
\newblock URL \url{https://arxiv.org/abs/1607.00071}.

\bibitem[Bayer and Teichmann(2006)]{bayer2006}
Christian Bayer and Josef Teichmann.
\newblock The proof of {Tchakaloff}'s theorem.
\newblock \emph{Proceedings of the American Mathematical Society}, 2006.
\newblock URL \url{https://arxiv.org/abs/math/0502473}.

\bibitem[Villani(2009)]{villani2009}
C{\'e}dric Villani.
\newblock \emph{Optimal Transport: Old and New}, volume 338 of
  \emph{Grundlehren der mathematischen Wissenschaften}.
\newblock Springer, 2009.
\newblock \doi{10.1007/978-3-540-71050-9}.

\bibitem[Kallenberg(2002)]{kallenberg2002}
Olav Kallenberg.
\newblock \emph{Foundations of Modern Probability}.
\newblock Springer, 2nd edition, 2002.
\newblock \doi{10.1007/978-1-4757-4015-8}.

\bibitem[{National Institute of Standards and Technology}(2025)]{nistbessel}
{National Institute of Standards and Technology}.
\newblock {NIST Digital Library of Mathematical Functions}, section 10.25,
  2025.
\newblock URL \url{https://dlmf.nist.gov/10.25.E2}.
\newblock Equation 10.25.2: series for the modified Bessel function of the
  first kind.

\bibitem[Diaconis et~al.(2008)Diaconis, Khare, and Saloff-Coste]{diaconis2008}
Persi Diaconis, Kshitij Khare, and Laurent Saloff-Coste.
\newblock Gibbs sampling, exponential families and orthogonal polynomials.
\newblock \emph{Statistical Science}, 23\penalty0 (2):\penalty0 151--178, 2008.
\newblock \doi{10.1214/07-STS252}.
\newblock URL \url{https://arxiv.org/abs/0808.3852}.

\bibitem[Wolf et~al.(2018)Wolf, Angerer, and Theis]{wolf2018scanpy}
F.~Alexander Wolf, Philipp Angerer, and Fabian~J. Theis.
\newblock {SCANPY}: Large-scale single-cell gene expression data analysis.
\newblock \emph{Genome Biology}, 19:\penalty0 15, 2018.
\newblock \doi{10.1186/s13059-017-1382-0}.

\bibitem[McInnes et~al.(2018)McInnes, Healy, and Melville]{mcinnes2018umap}
Leland McInnes, John Healy, and James Melville.
\newblock {UMAP}: Uniform manifold approximation and projection for dimension
  reduction, 2018.
\newblock URL \url{https://arxiv.org/abs/1802.03426}.

\end{thebibliography}

\clearpage
\appendix

\setcounter{theorem}{0}
\renewcommand{\thetheorem}{\thesection.\arabic{theorem}}
\renewcommand{\theHtheorem}{appendix.\arabic{theorem}}
\section{Theory: statements and proofs}\label{app:theory}

This appendix gives the full statements and proofs.
After defining the setting, we express overlaps as ratios of moments and connect training regret to moment error.
We then prove moment aliasing, fixed- and growing-group recovery, approximate-fit recovery, and calibration bounds.

\subsection{Setting}\label{app:setting}

\paragraph{True model.}
A state $\Theta\sim\Pi$ takes values in a standard Borel space $\mathcal T$.
Given $\Theta=\theta$, observations are independent with law $P_\theta$ on a compact metric space $(\X,d)$.
Write $M=\int P_\theta\,\Pi(\dd\theta)$ for the marginal law of one observation and assume $M$ has full support.
A packet is a finite tuple $A=(x_1,\ldots,x_m)$ of observations, with $|A|=m$ and the empty packet $\varnothing$.
Packet products count repetitions; $A\uplus B$ denotes multiset union.

\paragraph{The common density class.}
Fix $0\le\ell\le 1\le u<\infty$, $0<\alpha\le1$, and $L\ge0$, and let
\begin{equation}\label{eq:class}
 \F=\Bigl\{f\in C(\X):\ \ell\le f\le u,\ \int f\,\dd M=1,\ |f(x)-f(y)|\le L\,d(x,y)^\alpha\Bigr\}.
\end{equation}
Write $\F_0\supset\F$ for the same class without the constraint $\int f\,\dd M=1$.
By the Arzel\`a--Ascoli theorem $\F_0$ and $\F$ are compact in the uniform norm.
On $\F_0$ the uniform topology coincides with the $L^2(M)$ topology: a continuous function vanishing $M$-almost everywhere vanishes on the support of $M$, which is $\X$, so $\|\cdot\|_{L^2(M)}$ is a metric on $\F_0$.
The identity map from the compact space $(\F_0,\|\cdot\|_\infty)$ to the metric space $(\F_0,\|\cdot\|_{L^2(M)})$ is a continuous bijection, hence a homeomorphism.
The lower bound $\ell$ may be zero.
A positive bound is used only as one sufficient condition at approximate fit (Proposition~\ref{prop:log-tail}).
We assume $P_\theta\ll M$ for $\Pi$-almost every $\theta$, and that $f_\theta=\dd P_\theta/\dd M$ has a jointly measurable version with $f_\theta\in\F$ for $\Pi$-almost every $\theta$.
Set $f_\theta=1$ on the exceptional null set.
Then $\theta\mapsto f_\theta$ is Borel into $\F$, since evaluations on a countable dense set generate the Borel sets of $\F_0$.
Write $\nustar$ for the law of $f_\Theta$ on $\F$.

\paragraph{Evidence models.}
An evidence model consists of a standard Borel latent space $\Z$, a prior $P_0$ on $\Z$, and a jointly measurable evidence function $g_z(x)$ with $g_z\in\F_0$ for every $z$, that is, bounded in $[\ell,u]$ and Hölder, and satisfying the prior normalization
\begin{equation}\label{eq:prior-normalization}
 \int g_z(x)\,P_0(\dd z)=1\qquad\text{for every }x\in\X.
\end{equation}
The same argument makes $z\mapsto g_z$ Borel into $\F_0$.
Write $\nu$ for the law of $g_Z$, $Z\sim P_0$.
The model is \emph{calibrated} if also $\int g_z\,\dd M=1$, that is $g_z\in\F$, for $P_0$-almost every $z$.
Section~\ref{app:calibration} shows that fitting overlaps enforces calibration.

\paragraph{Moments and posteriors.}
For a Borel probability law $\zeta$ on $\F_0$ and $n\ge1$, define the moment functions
\begin{equation}\label{eq:moments}
 T^\zeta_n(x_1,\ldots,x_n)=\int\prod_{i=1}^n f(x_i)\,\zeta(\dd f),\qquad T^\zeta_0=1.
\end{equation}
We write $T^*_n=T^{\nustar}_n$ and $\widehat T_n=T^{\nu}_n$.
By the definition of $M$, $\int f_\theta(x)\Pi(\dd\theta)=1$ for $M$-almost every $x$.
The left side is continuous in $x$ by dominated convergence and equicontinuity of $\F$, so it equals one everywhere.
Together with \eqref{eq:prior-normalization}, both laws have \emph{barycenter one}: $T^*_1=\widehat T_1=1$.
Moment functions are continuous because $\F_0$ is bounded and equicontinuous.
For a barycenter-one law, bound $n-1$ factors by $u$ and integrate the remaining factor to obtain $T^\zeta_n\le u^{n-1}$.
If $\zeta$ is concentrated on $\F$, Tonelli's theorem gives $\int T^\zeta_n\,\dd M^{\otimes n}=1$.

For a packet $A$ of size $m$, write $L_A(f)=\prod_{x\in A}f(x)$.
The true and learned posterior densities, relative to $\Pi$ and $P_0$, are
\begin{equation}\label{eq:posteriors}
 q_A(\theta)=\frac{L_A(f_\theta)}{T^*_m(A)},\qquad
 \qhat_A(z)=\frac{L_A(g_z)}{\widehat T_m(A)}.
\end{equation}
True and reported information are
\begin{equation}\label{eq:information-app}
 \Istar(A)=\int q_A\log q_A\,\dd\Pi=\KL(\Pi(\cdot\mid A)\,\|\,\Pi),\qquad
 \Ihat(A)=\int\qhat_A\log\qhat_A\,\dd P_0=\KL(\qhat_AP_0\,\|\,P_0).
\end{equation}
Both depend on the models only through $\nustar$ and $\nu$.
For example,
\[
 \Ihat(A)=\int\frac{L_A(f)}{\widehat T_m(A)}\log\frac{L_A(f)}{\widehat T_m(A)}\,\nu(\dd f).
\]
A packet of size $m$ drawn from the true model has law $M_m$, with density $T^*_m$ relative to $M^{\otimes m}$.
The quantities controlled below are
\begin{equation}\label{eq:Em}
 E_m=\E_{A\sim M_m}\bigl|\Ihat(A)-\Istar(A)\bigr|,\qquad I_m=\E_{A\sim M_m}\Istar(A)=I(\Theta;A).
\end{equation}

\paragraph{Training experiment.}
Packet sizes are drawn from probabilities $\rho_0,\ldots,\rho_b$ with $\rho_j>0$ for $1\le j\le b$.
Let $\mu_b=\sum_j\rho_jM_j$ be the law of a packet of random size.
A matched pair $(A,B)\sim\Pplus$ draws $\Theta$, two sizes independently from $\rho$, and two packets that are independent given $\Theta$.
An independent pair has law $\Pminus=\mu_b\otimes\mu_b$.
The learned overlap is $\rhat(A,B)=\int\qhat_A\qhat_B\,\dd P_0$, with $\qhat_\varnothing=1$, and the overlap error is
\begin{equation}\label{eq:Db}
 D_b^2=\E_{\Pminus}\bigl(\rhat-\rstar\bigr)^2,\qquad \rstar=\frac{\dd\Pplus}{\dd\Pminus}.
\end{equation}
When $\ell=0$, we assume that $\widehat T_j$ is positive wherever $T^*_j$ is, for $1\le j\le b$, so that the learned overlaps of training pairs are defined.

\subsection{Overlaps are ratios of moments}\label{app:overlaps}

\begin{lemma}[Overlap identities]\label{lem:overlap}
For packets $A,B$ of sizes $j,k$, $P_-$-almost surely,
\begin{equation}\label{eq:overlap-ratio}
 \rstar(A,B)=\frac{T^*_{j+k}(A,B)}{T^*_j(A)T^*_k(B)}=\int q_Aq_B\,\dd\Pi,\qquad
 \rhat(A,B)=\frac{\widehat T_{j+k}(A,B)}{\widehat T_j(A)\widehat T_k(B)}.
\end{equation}
\end{lemma}

\begin{proof}
On the block of sizes $(j,k)$, $\Pplus$ has density $\rho_j\rho_kT^*_{j+k}(A,B)$ relative to $M^{\otimes j}\otimes M^{\otimes k}$, because the two packets are conditionally independent given $\Theta$.
The law $\Pminus$ has density $\rho_j\rho_kT^*_j(A)T^*_k(B)$, which vanishes only where the first density does, because $T^*_{j+k}(A,B)$ is at most $u^kT^*_j(A)$ and at most $u^jT^*_k(B)$.
Taking the ratio gives the first expression.
Dividing $L_A(f_\theta)L_B(f_\theta)$ by $T^*_j(A)T^*_k(B)$ and integrating gives the second.
The learned identity is the same calculation with $\nu$.
\end{proof}

Write $r_{*,jk}$ and $\rhat_{jk}$ for the restrictions of the overlaps to the size block $(j,k)$.
Packets with an empty side contribute nothing to $D_b$, since both overlaps equal one there.
Hence $D_b^2=\sum_{j,k=1}^b\rho_j\rho_k\delta_{jk}^2$ with $\delta_{jk}^2=\int(\rhat-\rstar)^2T^*_jT^*_k\,\dd M^{\otimes(j+k)}$.

\begin{lemma}[Exact fit is moment equality]\label{lem:exact-fit}
$D_b=0$ if and only if $\widehat T_n=T^*_n$ on $\X^n$ for every $n\le2b$.
\end{lemma}

\begin{proof}
If the moments agree through degree $2b$, every overlap in \eqref{eq:overlap-ratio} agrees.
Conversely, suppose $D_b=0$.
Then $\rhat=\rstar$ almost everywhere where the block weight $\rho_j\rho_kT^*_jT^*_k$ is positive, $1\le j,k\le b$.
Since $T_1=1$ for both laws, induct on $2\le n\le2b$, writing $n=j+k$ with $1\le j,k\le b$.
Where $T^*_jT^*_k>0$, the inductive hypothesis and \eqref{eq:overlap-ratio} give $\widehat T_n=\rhat_{jk}\widehat T_j\widehat T_k=r_{*,jk}T^*_jT^*_k=T^*_n$ almost everywhere.
Where $T^*_j(A)=0$, the hypothesis gives $\widehat T_j(A)=0$, and both $T^*_n(A,B)$ and $\widehat T_n(A,B)$ vanish, since each is at most $u^k$ times the corresponding moment of $A$; the case $T^*_k(B)=0$ is symmetric.
Both moment functions are continuous and $M$ has full support, so they agree everywhere.
\end{proof}

The empty packet therefore plays no role in identification; it is needed only to fix the scale of InfoNCE scores (Proposition~\ref{prop:nce}).

\subsection{Overlap-matching objectives}\label{app:objectives}

For a twice continuously differentiable, strictly convex $\phi:(0,\infty)\to\R$ and a positive measurable score $t$ on packet pairs, define
\begin{equation}\label{eq:proper-ratio}
 \mathcal L_\phi(t)=\E_{\Pminus}\bigl[t\phi'(t)-\phi(t)\bigr]-\E_{\Pplus}\bigl[\phi'(t)\bigr],
\end{equation}
and its regret $\Delta_\phi(t)=\mathcal L_\phi(t)-\mathcal L_\phi(\rstar)$, whenever the expectations are finite.
This is density-ratio matching under the Bregman divergence of $\phi$ \citep{sugiyama2012,menon2016}.
Overlap matching takes $t=\rhat$.

\begin{proposition}[Regret controls overlap error]\label{prop:bregman}
$\Delta_\phi(t)=\E_{\Pminus}B_\phi(\rstar,t)$, where $B_\phi(r,s)=\phi(r)-\phi(s)-\phi'(s)(r-s)\ge0$ vanishes only at $r=s$; hence $\Delta_\phi(t)=0$ if and only if $t=\rstar$ $\Pminus$-almost surely.
If $\rstar,t\le R$ and $c_\phi(R)=\inf_{0<s\le R}\phi''(s)>0$, then $\E_{\Pminus}(t-\rstar)^2\le 2\Delta_\phi(t)/c_\phi(R)$.
For the generators
\begin{equation}\label{eq:generators}
 \phi_{\exp}(t)=t\log t-t,\qquad
 \phi_a(t)=t\log t-(t+a)\log(t+a)+a\log a,\qquad
 \phi_{\rm LS}(t)=t^2/2,
\end{equation}
\eqref{eq:proper-ratio} with $s=\log t$ is, respectively,
\begin{equation}\label{eq:losses}
\begin{aligned}
 \Lexp&=-\E_{\Pplus}s+\E_{\Pminus}e^s,\\
 \mathcal L_a&=\E_{\Pplus}\operatorname{softplus}(\log a-s)+a\,\E_{\Pminus}\operatorname{softplus}(s-\log a),\\
 \mathcal L_{\rm LS}&=-\E_{\Pplus}t+\tfrac12\E_{\Pminus}t^2,
\end{aligned}
\end{equation}
with $C(R)=2/c_\phi(R)$ equal to $C_{\exp}(R)=2R$, $C_a(R)=2R(R+a)/a$, and $C_{\rm LS}=2$.
\end{proposition}

\begin{proof}
Since $\dd\Pplus=\rstar\,\dd\Pminus$, $\E_{\Pplus}\phi'(t)=\E_{\Pminus}[\rstar\phi'(t)]$, so $\mathcal L_\phi(t)=\E_{\Pminus}[t\phi'(t)-\phi(t)-\rstar\phi'(t)]$ and $\mathcal L_\phi(\rstar)=-\E_{\Pminus}\phi(\rstar)$.
Subtracting gives the Bregman identity.
Strict convexity gives nonnegativity and the equality case.
Taylor's theorem with integral remainder, $B_\phi(r,s)=\int_s^r(r-v)\phi''(v)\,\dd v$, gives $B_\phi(r,s)\ge c_\phi(R)(r-s)^2/2$ when $r,s\le R$.
For the generators, $\phi_{\exp}'=\log t$ and $t\phi_{\exp}'-\phi_{\exp}=t$; $\phi_a'=\log\{t/(t+a)\}$ and $t\phi_a'-\phi_a=a\log(1+t/a)$; the losses follow by substitution.
The second derivatives are $1/t$, $a/\{t(t+a)\}$, and $1$.
\end{proof}

\begin{proposition}[Exponential objective as agreement plus pooled calibration]\label{prop:pooled}
Let $\bar q=\int\qhat_A\,\mu_b(\dd A)$ be the average learned posterior density.
Then $\E_{\Pminus}\rhat=\int\bar q^2\,\dd P_0=1+\|\bar q-1\|^2_{L^2(P_0)}$, so
\begin{equation}\label{eq:lean-objective}
 \Lexp(\rhat)=-\E_{\Pplus}\log\ip{\qhat_A}{\qhat_B}_{P_0}+\|\bar q-1\|^2_{L^2(P_0)}+1 .
\end{equation}
\end{proposition}

\begin{proof}
Under $\Pminus$ the packets are independent with the same law, so Tonelli's theorem gives $\E\int\qhat_A\qhat_B\,\dd P_0=\int\bar q^2\,\dd P_0$.
Every posterior density integrates to one, so $\int\bar q\,\dd P_0=1$ and $\int\bar q^2=1+\int(\bar q-1)^2$.
\end{proof}

The first term rewards overlap between posteriors of the same object; the second penalizes the deviation of their average from the prior.

\paragraph{InfoNCE with an empty anchor.}
With $N=K+1$ candidates, draw an anchor $A$, an index $I$ uniformly from $\{1,\ldots,N\}$, a matched candidate $B_I$, and $K$ independent candidates $B_i\sim\mu_b$.
For a positive score $t$, the InfoNCE objective is $\Lnce(t)=\E\bigl[-\log\{t(A,B_I)/\sum_it(A,B_i)\}\bigr]$, and $\varepsilon(t)=\Lnce(t)-\Lnce(\rstar)$.
Softmax normalization makes $\Lnce$ invariant to multiplying all of an anchor's scores by a common factor.
Overlap matching fixes this scale through the identity $\rhat(A,\varnothing)=1$, which matches $\rstar(A,\varnothing)=1$.

\begin{proposition}[Anchored InfoNCE controls overlap error]\label{prop:nce}
Suppose $\rho_0>0$ and $t(A,\varnothing)=1$ for every $A$.
Then $\varepsilon(t)\ge0$, with equality at $t=\rstar$, and
\begin{equation}\label{eq:nce-bridge}
 \rho_0\,\E_{\Pminus}B_\psi(\rstar,t)\le\varepsilon(t),\qquad \psi(t)=t\log t-(t+1)\log(t+1).
\end{equation}
Consequently, if $\rstar,t\le R$, then $\E_{\Pminus}(t-\rstar)^2\le 2R(R+1)\varepsilon(t)/\rho_0$, for every number of negatives $K\ge1$.
\end{proposition}

\begin{proof}
Relative to $\mu_b^{\otimes(N+1)}$, the tuple $(A,B_1,\ldots,B_N)$ has density $S/N$ with $S=\sum_i\rstar(A,B_i)$, and the conditional law of $I$ given the tuple is $p_i=\rstar(A,B_i)/S$.
Write $\hat p_i=t(A,B_i)/\sum_jt(A,B_j)$.
Properness of the logarithmic score gives $\varepsilon(t)=\int (S/N)\KL(p\|\hat p)\,\dd\mu_b^{\otimes(N+1)}\ge0$.

For a pair $i<j$, let $\kappa_{ij}$ be the KL divergence between the two-point distributions obtained by conditioning $p$ and $\hat p$ on $\{i,j\}$.
Direct expansion gives
\[
 (p_i+p_j)\kappa_{ij}=p_i\log\frac{p_i}{\hat p_i}+p_j\log\frac{p_j}{\hat p_j}-(p_i+p_j)\log\frac{p_i+p_j}{\hat p_i+\hat p_j}.
\]
Summing over pairs, the first two terms give $(N-1)\KL(p\|\hat p)$.
The last terms sum to a nonnegative quantity by the log-sum inequality, because $\sum_{i<j}(p_i+p_j)=\sum_{i<j}(\hat p_i+\hat p_j)=N-1$.
Hence $\sum_{i<j}(p_i+p_j)\kappa_{ij}\le(N-1)\KL(p\|\hat p)$.
Multiplying by $S/N$ cancels the conditioning: $(S/N)(p_i+p_j)=\{\rstar(A,B_i)+\rstar(A,B_j)\}/N$, and $\kappa_{ij}$ depends only on $(A,B_i,B_j)$.
Integrating, every pair contributes the same integral, so
\[
 \varepsilon(t)\ge\frac{1}{N(N-1)}\cdot\frac{N(N-1)}{2}\int\bigl\{\rstar(A,B)+\rstar(A,B')\bigr\}\kappa(A,B,B')\,\mu_b(\dd A)\mu_b(\dd B)\mu_b(\dd B').
\]
The integrand is nonnegative.
Keep only the two disjoint events where exactly one of $B,B'$ is empty: on $\{B'=\varnothing\ne B\}$ the law of $(B,B')$ is the restriction of $\mu_b$ to nonempty packets times $\rho_0\delta_\varnothing$, and symmetrically.
On them $\rstar=t=1$ at the empty candidate, and with $r=\rstar(A,B)$, $s=t(A,B)$ at the nonempty one, the Bernoulli divergence satisfies
\[
 (r+1)\,\KL\Bigl(\tfrac{r}{r+1}\Bigm\|\tfrac{s}{s+1}\Bigr)=r\log\frac rs-(r+1)\log\frac{r+1}{s+1}=B_\psi(r,s).
\]
The two events together give $\varepsilon(t)\ge\rho_0\int B_\psi(\rstar,t)\,\dd\Pminus$, where the empty part of $\Pminus$ contributes $B_\psi(1,1)=0$.
Since $\psi''(v)=1/\{v(v+1)\}\ge1/\{R(R+1)\}$ on $(0,R]$, Taylor's theorem completes the proof.
\end{proof}

These curvature bounds require bounded ratios but no calibration.
They apply on the singleton block, where both overlaps are at most $u$.
For InfoNCE, $C(R)=2R(R+1)/\rho_0$, with $\varepsilon$ replacing $\Delta$.

\paragraph{From regret to moment errors.}
The recovery theorems use the moment errors $\eta_n=\|\widehat T_n-T^*_n\|_{L^1(M^{\otimes n})}$, $n\le2b$.
These can be controlled without bounding overlaps.
Write $T^\wedge_j=\min(T^*_j,\widehat T_j)$ and, for $1\le j,k\le b$, define the trimmed overlap error and the block regret
\[
 e_{jk}=\int T^\wedge_j(A)\,T^\wedge_k(B)\,\bigl|\rhat(A,B)-\rstar(A,B)\bigr|\,\dd M^{\otimes(j+k)},\qquad
 \Delta_{jk}=\int B_\phi\bigl(\rstar,\rhat\bigr)\,T^*_jT^*_k\,\dd M^{\otimes(j+k)},
\]
so that $\Delta=\sum_{j,k}\rho_j\rho_k\Delta_{jk}$ and $\Delta_{jk}\le\Delta/\rho_{\min}^2$ with $\rho_{\min}=\min_{1\le j\le b}\rho_j$.

\begin{lemma}[Trimming]\label{lem:trim}
For calibrated evidence and $1\le j,k\le b$, $\eta_{j+k}\le\eta_j+\eta_k+e_{jk}$.
Moreover, $e_{jk}\le2\Delta_{jk}^{1/2}$ for the exponential loss, $e_{jk}\le(2\Delta_{jk})^{1/2}$ for least squares, and, for the logistic loss with weight $a$, every $\epsilon>0$ and $R=u^{\min(j,k)}/\epsilon$,
$e_{jk}\le4\epsilon+\{2\Delta_{jk}R(R+a)/a\}^{1/2}$.
For raw evidence, $\eta_{j+k}\le u^k\eta_j+u^j\eta_k+e_{jk}$, the least-squares bridge is unchanged, the factor $2$ in the exponential bridge becomes $\{2(1+B_{j+k})\}^{1/2}$ with $B_n=\int c^n\,\dd P_0$, and $4\epsilon$ in the logistic bridge becomes $(2+u^j+u^k)\epsilon$.
\end{lemma}

\begin{proof}
Write $a_1=T^*_j(A)$, $\hat a_1=\widehat T_j(A)$, $a_2=T^*_k(B)$, $\hat a_2=\widehat T_k(B)$, and $W=\min(a_1,\hat a_1)\min(a_2,\hat a_2)$.
Since $T^*_{j+k}=\rstar a_1a_2$ and $\widehat T_{j+k}=\rhat\hat a_1\hat a_2$,
\[
 |\widehat T_{j+k}-T^*_{j+k}|\le W|\rhat-\rstar|+\rstar(a_1a_2-W)+\rhat(\hat a_1\hat a_2-W).
\]
Here $a_1a_2-W\le(a_1-\hat a_1)_+a_2+a_1(a_2-\hat a_2)_+$.
Integrating $T^*_{j+k}(A,B)$ over $B$ gives $T^*_j(A)$ by calibration, so $\int\rstar(A,B)a_2\,M^{\otimes k}(\dd B)=1$, and similarly for the other side.
The second term therefore integrates to at most $\int(a_1-\hat a_1)_++\int(a_2-\hat a_2)_+$, and calibration of the learned evidence gives the same bound for the third term with the signs reversed.
Together they give $\eta_j+\eta_k$.
For raw evidence, integrating $\widehat T_{j+k}(A,B)$ over $B$ gives $\int L_A(g_z)c(z)^k\,P_0(\dd z)\le u^k\widehat T_j(A)$ instead, so the third term costs at most $u^k\int(\hat a_1-a_1)_++u^j\int(\hat a_2-a_2)_+$; the same factors enter the bridges below, together with $\int\widehat T_{j+k}=B_{j+k}$.

For the bridges, $W\le a_1a_2$ and $\int W\le1$, so $\int W^2/(a_1a_2)\le1$.
Cauchy--Schwarz gives $e_{jk}\le\{\int a_1a_2(\rhat-\rstar)^2\}^{1/2}=(2\Delta_{jk})^{1/2}$ for least squares.
For the exponential loss, $B_{\phi_{\exp}}(r,s)=r\log(r/s)-r+s\ge(\sqrt r-\sqrt s)^2$, because $\log x\ge1-1/x$ with $x=\sqrt{r/s}$.
Since $\int W\rstar\le\int T^*_{j+k}=1$ and $\int W\rhat\le\int\widehat T_{j+k}=1$, Cauchy--Schwarz applied to $|\rhat-\rstar|=|\sqrt{\rhat}-\sqrt{\rstar}|(\sqrt{\rhat}+\sqrt{\rstar})$ gives $e_{jk}\le\Delta_{jk}^{1/2}\{2\int W(\rstar+\rhat)\}^{1/2}\le2\Delta_{jk}^{1/2}$.
For the logistic loss, where both $\min(a_1,\hat a_1)$ and $\min(a_2,\hat a_2)$ exceed $\epsilon$, both overlaps are at most $R$, because $q_A\le u^j/T^*_j(A)$ and $\qhat_A\le u^j/\widehat T_j(A)$, and symmetrically in $B$.
There $\phi_a''\ge a/\{R(R+a)\}$, and the least-squares argument gives the second term of the bound.
Where $\min(a_1,\hat a_1)\le\epsilon$, the integrals of $W\rstar$ and of $W\rhat$ are each at most $\epsilon$ by the identities above, and similarly for the second packet, which gives $4\epsilon$.
\end{proof}

\begin{corollary}[Regret controls the moment errors]\label{cor:moment-bridge}
For calibrated evidence and $2\le n\le2b$,
\[
 \begin{aligned}
  \eta_n&\le\frac{2(n-1)}{\rho_{\min}}\sqrt{\Delta_{\exp}}
    &&\text{(exponential)},\\
  \eta_n&\le\frac{n-1}{\rho_{\min}}\sqrt{2\Delta_{\rm LS}}
    &&\text{(least squares)},\\
  \eta_n&\le4\sqrt2\,(n-1)\,u^{b/2}
    \left(\frac{\Delta_a}{a\rho_{\min}^2}\right)^{1/4}
    &&\text{(logistic)}.
 \end{aligned}
\]
The logistic bound requires $\Delta_a\le4\rho_{\min}^2/a^3$.
Anchored InfoNCE satisfies the logistic bound with $a=1$ and $\Delta_a$ replaced by $\varepsilon/\rho_0$, for any number of negatives.
No lower density bound is needed.
\end{corollary}

\begin{proof}
Split $n$ into $\lceil n/2\rceil+\lfloor n/2\rfloor$, and each part again, until all parts are single observations, for which $\eta_1=0$.
All parts have size at most $b$, and there are $n-1$ splits, each costing at most $\max_{j,k}e_{jk}$ by Lemma~\ref{lem:trim}.
Insert $\Delta_{jk}\le\Delta/\rho_{\min}^2$.
For the logistic loss, write $U=u^{\min(j,k)}$ and $\delta=\Delta_a/\rho_{\min}^2$.
If $a\epsilon\le U$, then $R+a\le2R$ and the bound of Lemma~\ref{lem:trim} is at most $4\epsilon+2U(\delta/a)^{1/2}/\epsilon$.
The choice $\epsilon^2=U(\delta/a)^{1/2}/2$ gives $4\sqrt2\,U^{1/2}(\delta/a)^{1/4}$, and it satisfies $a\epsilon\le U$ when $\delta\le4/a^3$, since $U\ge1$.
For InfoNCE, \eqref{eq:nce-bridge} gives $\Delta_\psi\le\varepsilon/\rho_0$, and $\psi=\phi_1$.
\end{proof}

\subsection{Moment aliasing}\label{app:aliasing}

Exact fit can leave information undetermined when part of the population has a density on a finite-dimensional affine family.
Call $\{f_t:t\in K\}\subset\F$ a \emph{finite-dimensional affine family} if
\[
 f_t=g_0+\sum_{i=1}^pt_i\varphi_i.
\]
Here $p\ge1$, $K\subset\R^p$ is compact with nonempty interior, and $g_0,\varphi_1,\ldots,\varphi_p$ are continuous functions on $\X$.
The functions $\varphi_1,\ldots,\varphi_p$ are linearly independent.
On an alphabet of $d\ge2$ values, a class $\F$ containing all densities is such a family, with $K$ the probability simplex in $p=d-1$ coordinates.
Write $\mathcal P_N$ for the polynomials of degree at most $N$ on $\R^p$, and $I^\zeta(A)$ for the information that a population $\zeta$ assigns to a packet $A$, so that $\Istar=I^{\nustar}$ and $\Ihat=I^\nu$.

Calibration on a set $K$ with interior gives $\int g_0\,\dd M=1$ and $\int\varphi_i\,\dd M=0$.
Thus $g_0,\varphi_1,\ldots,\varphi_p$ are linearly independent, and the evaluations $t\mapsto f_t(x)$ span all affine functions of $t$.
Matching the density moments through degree $N$ is therefore equivalent to matching the coordinate moments through degree $N$ for laws on this family.

\begin{proposition}[Moment aliasing]\label{prop:aliasing}
Let $\{f_t:t\in K\}\subset\F$ be a finite-dimensional affine family.
Suppose $\nustar\ge\lambda\nu_1$ for some $\lambda>0$, where $\nu_1$ is the law of $f_t$ for $t\sim\mu_1$.
Assume the law $\mu_1$ on $K$ is not concentrated on the zero set of any nonzero $q\in\mathcal P_{2b}$ that is nonnegative on $K$.
This holds whenever $\mu_1$ has a nonzero absolutely continuous part, because the zero set of a nonzero polynomial is a Lebesgue null set.
Then there is a barycenter-one law $\nu\ne\nustar$ on $\F$ with $T^\nu_n=T^*_n$ for every $n\le2b$ and $E_m>0$ for every $1\le m\le2b$.
The evidence model $\Z=\F$, $P_0=\nu$, $g_z=z$ is calibrated, has population $\nu$ and $D_b=0$, and has zero population regret under every objective of Section~\ref{app:objectives} for which the regret is defined.
\end{proposition}

\begin{proof}
Let $v(t)=(t^\alpha)_{|\alpha|\le2b}$ collect the monomials of degree at most $2b$, and let $\mathcal C$ be the convex cone of the moment vectors $\int v\,\dd\mu$ of finite positive measures $\mu$ on $K$.
A measure with moment vector $c$ has mass $c_0$, the coordinate of the constant monomial.
Let $c_1=\int v\,\dd\mu_1$.

\emph{Step 1: $c_1$ is an interior point of $\mathcal C$.}
The cone $\mathcal C$ is closed: convergent moment vectors have bounded mass, and finite measures of bounded mass on compact $K$ are weakly compact.
The monomials are linearly independent on $K$, which has nonempty interior, so $\mathcal C$ lies in no hyperplane and has nonempty interior.
If $c_1$ were a boundary point, a supporting hyperplane would give $a\ne0$ with $\ip ac\ge0$ for $c\in\mathcal C$ and $\ip a{c_1}=0$.
Then $q=\ip a{v(\cdot)}$ would be a nonzero element of $\mathcal P_{2b}$, nonnegative on $K$ because $v(t)\in\mathcal C$, with $\int q\,\dd\mu_1=0$, and $\mu_1$ would be concentrated on its zero set.

\emph{Step 2: the moments determine only the integrals of polynomials.}
Let $\psi$ be continuous on $K$.
For $c\in\mathcal C$, consider the positive measures $\mu$ on $K$ with $\int v\,\dd\mu=c$.
Let $V(c)$ and $W(c)$ be the supremum and infimum of $\int\psi\,\dd\mu$ over these measures.
Both are finite because $\mu(K)=c_0$.
Mixing two measures mixes their moment vectors, so $V$ is concave and $W$ is convex, and both are positively homogeneous.
Suppose that $V(c_1)=W(c_1)$.
The concave function $V-W\ge0$ then vanishes at an interior point of $\mathcal C$.
For any $c\in\mathcal C$, $c_1$ is a proper convex combination of $c$ and another point of $\mathcal C$.
Nonnegativity and concavity force $V(c)-W(c)=0$.
So $V=W$ is concave and convex, hence affine, and by homogeneity $V(c)=\ip ac$ for some $a$.
The unit mass at $t$ gives $W(v(t))\le\psi(t)\le V(v(t))$, so $\psi=\ip a{v(\cdot)}$ on $K$.
Consequently, if $\psi$ coincides on $K$ with no element of $\mathcal P_{2b}$, then $W(c_1)<V(c_1)$, and some probability law $\mu'$ on $K$ has the moments of $\mu_1$ through degree $2b$ but $\int\psi\,\dd\mu'\ne\int\psi\,\dd\mu_1$.

\emph{Step 3: the likelihood term is not a polynomial.}
For a packet $A$, $r_A(t)=L_A(f_t)=\prod_{x\in A}f_t(x)$ is a polynomial that is nonnegative on $K$, and $\psi_A=r_A\log r_A$, with $0\log0=0$, is continuous on $K$.
Suppose that $r_A$ is not constant and that $\psi_A$ coincides on $K$ with a polynomial.
Since $r_A|\nabla r_A|^2$ is a nonzero polynomial, there is an interior point $t_0$ of $K$ with $r_A(t_0)>0$ and $\nabla r_A(t_0)\ne0$.
On the line through $t_0$ in the direction of this gradient, $\rho(s)=r_A(t_0+s\nabla r_A(t_0))$ is a nonconstant polynomial, and $\rho\log\rho$ equals a polynomial $Q$ near $s=0$.
Differentiating $\log\rho=Q/\rho$ gives $\rho'/\rho=(Q/\rho)'$, an identity between rational functions.
At a complex root of $\rho$ of multiplicity $k$, the left side has a simple pole with residue $k$, whereas the derivative of a rational function has residue zero at each of its poles.
Hence $\psi_A$ coincides on $K$ with no polynomial unless $r_A$ is constant.

\emph{Step 4: an alias for one packet.}
Let $A$ have size $1\le m\le2b$, with $r_A$ not constant on $K$ and $T^*_m(A)>0$.
By Steps 1--3 there is a law $\mu'$ on $K$ with the moments of $\mu_1$ through degree $2b$ and $\int\psi_A\,\dd\mu'\ne\int\psi_A\,\dd\mu_1$.
Let $\nu_1'$ be the law of $f_t$ for $t\sim\mu'$.
Then $\nu'=\nustar-\lambda\nu_1+\lambda\nu_1'$ is a probability law on $\F$.
For $n\le2b$, $\prod_{j\le n}f_t(x_j)$ is a polynomial in $t$ of degree at most $n$, so $T^{\nu_1'}_n=T^{\nu_1}_n$ and $T^{\nu'}_n=T^*_n$; in particular $\nu'$ has barycenter one.
By \eqref{eq:information-app}, a population $\zeta$ with $T^\zeta_m(A)=T^*_m(A)$ has $I^\zeta(A)=\int L_A(f)\log L_A(f)\,\zeta(\dd f)/T^*_m(A)-\log T^*_m(A)$, which is affine in $\zeta$, so
\begin{equation}\label{eq:alias-gap}
 T^*_m(A)\bigl\{I^{\nu'}(A)-\Istar(A)\bigr\}=\lambda\Bigl(\int\psi_A\,\dd\mu'-\int\psi_A\,\dd\mu_1\Bigr)\ne0 .
\end{equation}

\emph{Step 5: one alias for all sizes.}
Choose $x_0$ where at least one $\varphi_i(x_0)\ne0$, and for $1\le m\le2b$ let $A_m$ consist of $m$ copies of $x_0$.
Then $r_{A_m}(t)=f_t(x_0)^m$ is not constant, and $T^*_m(A_m)\ge\lambda\int f_t(x_0)^m\,\mu_1(\dd t)>0$, because $t\mapsto f_t(x_0)$ is a nonzero element of $\mathcal P_{2b}$ that is nonnegative on $K$.
Let $\mu'_m$ be the law of Step 4 for $A_m$.
For weights $w_1,\ldots,w_{2b}>0$ with $\sum_mw_m<1$, let $\mu'_w=(1-\sum_mw_m)\mu_1+\sum_mw_m\mu'_m$, which has the moments of $\mu_1$ through degree $2b$, and define $\nu_w$ from $\mu'_w$ as $\nu'$ was defined from $\mu'$.
For each $k$, $\int\psi_{A_k}\,\dd(\mu'_w-\mu_1)=\sum_mw_m\int\psi_{A_k}\,\dd(\mu'_m-\mu_1)$ is a linear function of $w$ whose coefficient of $w_k$ is not zero, so it vanishes only on a hyperplane.
Finitely many hyperplanes do not cover the open set of admissible weights; choose $w$ outside them and let $\nu=\nu_w$.
The identity in \eqref{eq:alias-gap}, with $\mu'_w$ in place of $\mu'$, then gives $I^\nu(A_k)\ne\Istar(A_k)$ for every $1\le k\le2b$.
Both sides are continuous in the packet where $T^*_k>0$, because $\F$ is bounded and equicontinuous, so the inequality holds on an open set of packets of size $k$, which has positive $M_k$-probability because $M$ has full support.
Hence $E_k>0$.

\emph{Step 6: the model.}
With $\Z=\F$, $P_0=\nu$, and $g_z=z$, prior normalization is the barycenter identity $T^\nu_1=1$, every $g_z$ lies in $\F$, and the population of the model is $\nu$.
Lemma~\ref{lem:exact-fit} gives $D_b=0$, so $\rhat=\rstar$ $\Pminus$-almost surely, and the regrets of Propositions~\ref{prop:bregman} and~\ref{prop:nce} vanish whenever defined.
\end{proof}

The hypothesis cannot be dropped: a complete population is $2$-identified (Proposition~\ref{prop:complete}), and then no alias exists for $b\ge2$.
A population that has a component with a density on a finite-dimensional affine family is never complete, because the evaluations are affine functions of $t$ on the family.

More generally, Tchakaloff's theorem gives a finitely supported law with the same moments through any fixed degree \citep{bayer2006}.
Thus a population with infinite support on such a family is never identified from a fixed group size.
Proposition~\ref{prop:aliasing} also establishes information error under its stated component condition.
Affine families need not have discrete observations: for $M$ uniform on the circle, $f_t(x)=1+(2t-1)\cos x$, $t\in[0,1]$, is such a family.
Mixing laws with mean $1/2$ have barycenter one, and the coin bags below also alias in this family.

\begin{remark}[The size of the ambiguity]\label{rem:aliasing-gap}
Step 2 also measures what exact fit leaves open.
Let $\nustar$ be carried by the family, with $t\sim\mu_*$ satisfying the condition of Proposition~\ref{prop:aliasing} and moment vector $c_*$, and let $|A|=m\le2b$ with $T^*_m(A)>0$.
Over the laws $\mu$ on $K$ with the moments of $\mu_*$ through degree $2b$, a convex and weakly compact set, the values of $\int\psi_A\,\dd\mu$ fill a closed interval, and its upper endpoint is
\[
 V(c_*)=\min\Bigl\{\int q\,\dd\mu_*:\ q\in\mathcal P_{2b},\ q\ge\psi_A\text{ on }K\Bigr\}.
\]
Every such $q$ gives $\int\psi_A\,\dd\mu\le\int q\,\dd\mu=\int q\,\dd\mu_*$.
The concave function $V$ has a supergradient $a$ at the interior point $c_*$.
Homogeneity gives $V(c_*)=\ip a{c_*}$ and $V(c)\le\ip ac$ on $\mathcal C$.
Thus $q=\ip a{v(\cdot)}\ge\psi_A$ attains the minimum.
The lower endpoint is the corresponding maximum over $q\le\psi_A$.
By \eqref{eq:alias-gap}, the information that these populations assign to $A$ therefore fills an interval containing $\Istar(A)$ of width
\[
 \frac{1}{T^*_m(A)}\min\Bigl\{\int(q_+-q_-)\,\dd\mu_*:\ q_\pm\in\mathcal P_{2b},\ q_-\le\psi_A\le q_+\text{ on }K\Bigr\},
\]
the error of the best one-sided approximation of $\psi_A$ by polynomials of degree $2b$.
When the family is all of $\F$, as for the full density simplex on a finite alphabet, this is the full range of the reports of evidence models with $D_b=0$.
If $L_A(f_t)$ is nonconstant, Step 3 makes this width positive.
Theorem~\ref{thm:no-floor} bounds the average error over packets through a two-sided approximation of $t\log t$.
Polynomial approximation thus describes both the ambiguity and the recovery bound.
The aliases can be taken finitely supported, by Carath\'eodory's theorem applied to the integrals of the monomials and of finitely many functions $\psi_A$, as in Tchakaloff's theorem \citep{bayer2006}.

For one-parameter families ($p=1$ and $K$ an interval), such as coins, the condition of Proposition~\ref{prop:aliasing} is also necessary.
If $\mu_*$ is concentrated on the zeros of a nonzero $q\in\mathcal P_{2b}$ that is nonnegative on $K$, so is every law on $K$ with its moments through degree $2b$.
There are at most $2b$ such zeros, and the masses at them are determined by these moments, so $\mu_*$ is the only such law.
A population carried by a one-parameter family is therefore either the only law on $K$ with its moments through degree $2b$, or aliased with wrong information.
\end{remark}

The following example is computed exactly in Figure~\ref{fig:aliasing}.

\begin{proposition}[The coin bags]\label{prop:coins}
Let $\X=\{-1,1\}$ with $M$ uniform, fix $0<a<1$, and let $f_t(x)=1+atx$ for $t\in[-1,1]$.
With $d(-1,1)=2$, $\alpha=1$, $L\ge a$, $\ell=1-a$, and $u=1+a$, these densities form the whole class $\F$, which we denote $\F_a$.
Identify laws on $\F_a$ with laws of $t$, and let
\begin{equation}\label{eq:binary-pair}
 \nu_{\mathrm E}=\tfrac18\delta_{-1}+\tfrac34\delta_0+\tfrac18\delta_1,\qquad
 \nu_{\mathrm O}=\tfrac12\delta_{-1/2}+\tfrac12\delta_{1/2}.
\end{equation}
\begin{enumerate}
\item Both have barycenter one, and $T^{\mathrm E}_n=T^{\mathrm O}_n$ for $n\le3$. Hence every packet law with at most three observations agrees, and $D_1=0$ when $\nu_{\mathrm E}$ is the true law and $\nu_{\mathrm O}$ the learned one.
\item For each single observation $x$, the true and reported information satisfy $\Istar(x)-\Ihat(x)=\mathcal E(a)/4-\mathcal E(a/2)>0$, where $\mathcal E(v)=\{(1+v)\log(1+v)+(1-v)\log(1-v)\}/2$.
\item $\nu_{\mathrm E}$ is $2$-identified among all laws on $\F_a$: any law of $t$ whose moments through degree four match equals $\nu_{\mathrm E}$.
\end{enumerate}
\end{proposition}

\begin{proof}
Expanding the product, $T_n(x_1,\ldots,x_n)=\sum_{S\subseteq\{1,\ldots,n\}}a^{|S|}\bigl(\prod_{i\in S}x_i\bigr)\E t^{|S|}$.
Hence $T_n$ for $n\le N$ agree if and only if $\E t^k$ agree for $k\le N$: the right side determines each $\E t^k$ by taking all $x_i=1$ and solving a triangular system.
Both laws have $\E t=\E t^3=0$ and $\E t^2=1/4$, while $\E t^4$ is $1/4$ and $1/16$.
This gives (i), with barycenter one following from $\E t=0$; $D_1=0$ follows from Lemma~\ref{lem:exact-fit}.
For (ii), $T_1=1$, so $I(x)=\E[(1+atx)\log(1+atx)]$, which equals $\mathcal E(a)/4$ under $\nu_{\mathrm E}$ and $\mathcal E(a/2)$ under $\nu_{\mathrm O}$.
The series $\mathcal E(v)=\sum_{k\ge1}v^{2k}/\{2k(2k-1)\}$ gives $\mathcal E(a)/4-\mathcal E(a/2)=\sum_{k\ge2}(1/4-4^{-k})a^{2k}/\{2k(2k-1)\}>0$.
For (iii), a matching law satisfies $\E[t^2(1-t^2)]=\E t^2-\E t^4=0$.
The integrand is nonnegative on $[-1,1]$ and vanishes only on $\{-1,0,1\}$, so the law is supported there.
The moments $\E t=0$ and $\E t^2=1/4$ then fix the weights $1/8,3/4,1/8$.
\end{proof}

The learned law in (i) is a legitimate calibrated evidence model: take $\Z=[-1,1]$, $P_0=\nu_{\mathrm O}$, and $g_z=f_z$.
For $b=1$, no nonzero quadratic vanishes on the three support points of $\nu_{\mathrm E}$, so Proposition~\ref{prop:aliasing} applies.
At $b=2$, part (iii) illustrates the one-parameter dichotomy of Remark~\ref{rem:aliasing-gap}.

\subsection{Fixed groups: identification}\label{app:fixed}

\begin{definition}[Identification]\label{def:identified}
The true law $\nustar$ is \emph{$b$-identified} if every Borel probability law $\nu$ on $\F$ with $T^\nu_n=T^*_n$ for all $n\le2b$ equals $\nustar$.
\end{definition}

Write $W_2$ for the Wasserstein distance between laws on $\F$ with cost $\|f-g\|^2_{L^2(M)}$.
Moment errors depend on a model only through $\nu$; write $\bar\eta_b(\nu)=\max_{n\le2b}\|T^\nu_n-T^*_n\|_{L^1(M^{\otimes n})}$.

\begin{lemma}[A modulus of identification]\label{lem:modulus}
If $\nustar$ is $b$-identified, the function
\[
 H_{*,b}(\delta)=\sup\bigl\{W_2^2(\nustar,\nu):\ \nu\text{ a barycenter-one law on }\F,\ \bar\eta_b(\nu)\le\delta\bigr\}
\]
is nondecreasing, bounded by $(u-\ell)^2$, equal to zero at zero, and $H_{*,b}(\delta)\to0$ as $\delta\downarrow0$.
\end{lemma}

\begin{proof}
Monotonicity and the bound are immediate.
If $\bar\eta_b(\nu)=0$, the continuous moment functions agree almost everywhere, hence everywhere because $M$ has full support, so $H_{*,b}(0)=0$ by identification.
The space of Borel probability laws on the compact metric space $\F$ is compact for weak convergence, and $W_2$ metrizes this convergence \citep{villani2009}.
The barycenter-one laws form a closed subset because $\nu\mapsto T^\nu_1(x)$ is weakly continuous.
The map $\nu\mapsto T^\nu_n$ is continuous from weak convergence to uniform convergence on $\X^n$.
Indeed, $f\mapsto L_{(x_1,\ldots,x_n)}(f)$ is $nu^{n-1}$-Lipschitz in the uniform norm, uniformly in the $x_i$, so $\|T^\nu_n-T^{\nu'}_n\|_\infty\le nu^{n-1}W_1(\nu,\nu')$ for the $1$-Wasserstein distance with uniform cost, which also metrizes weak convergence.
Hence $\bar\eta_b$ is weakly continuous.
If the modulus did not vanish at zero, there would be $\epsilon>0$ and laws $\nu_n$ with $\bar\eta_b(\nu_n)\to0$ and $W_2^2(\nustar,\nu_n)\ge\epsilon$.
A subsequence converges weakly to a barycenter-one $\nu'$ with $\bar\eta_b(\nu')=0$, so $\nu'=\nustar$, contradicting $W_2^2(\nustar,\nu_n)\ge\epsilon$.
\end{proof}

This non-constructive modulus depends on the conditioning of the moment problem.
Identification alone need not give good conditioning (Example~\ref{ex:vonmises}).

\begin{lemma}[A coupling of the original priors]\label{lem:coupling}
There is a law $\gamma$ on $\mathcal T\times\Z$ with marginals $\Pi$ and $P_0$ such that $\int\|f_\theta-g_z\|^2_{L^2(M)}\gamma(\dd\theta,\dd z)=W_2^2(\nustar,\nu)$.
\end{lemma}

\begin{proof}
Compactness of $\F\times\F$ gives an optimal coupling $\pi$ of $\nustar$ and $\nu$ \citep{villani2009}.
Disintegrate $\Pi$ under $\theta\mapsto f_\theta$ and $P_0$ under $z\mapsto g_z$ \citep{kallenberg2002}.
The resulting kernels $\kappa_*(f,\dd\theta)$ and $\kappa(g,\dd z)$ are concentrated on the corresponding fibers.
Then $\gamma=\int\kappa_*(f,\cdot)\otimes\kappa(g,\cdot)\,\pi(\dd f,\dd g)$ has the stated marginals and cost.
\end{proof}

\begin{theorem}[Fixed-group recovery]\label{thm:fixed}
If $\nustar$ is $b$-identified, then for every calibrated evidence model the coupling of Lemma~\ref{lem:coupling} has $h=W_2^2(\nustar,\nu)\le H_{*,b}(\bar\eta_b)$, and $D_b=0$ implies $E_m=0$ for every $m$.
At exact fit, for every packet $A$ with $T_m^*(A)>0$, the image of the learned posterior under $z\mapsto g_z$ equals the image of the true posterior under $\theta\mapsto f_\theta$.
The two posteriors therefore agree as distributions over observation laws.

\end{theorem}

\begin{proof}
The first claim combines Lemmas~\ref{lem:modulus} and~\ref{lem:coupling}.
If $D_b=0$, exact fit forces calibration (Proposition~\ref{prop:calibration}) and gives $\bar\eta_b=0$ (Lemma~\ref{lem:exact-fit}), so $\nu=\nustar$.
Then $\Ihat(A)=\Istar(A)$ for every packet with $T_m^*(A)>0$, because both depend on the models only through $\nu$ and $\nustar$.
By \eqref{eq:posteriors}, the posterior images have densities $L_A(f)/\widehat T_m(A)$ relative to $\nu$ and $L_A(f)/T_m^*(A)$ relative to $\nustar$.
These coincide when $\nu=\nustar$.
\end{proof}

\begin{corollary}[Posteriors up to a measure-preserving map]\label{cor:map}
Let $\nustar$ be $b$-identified and $D_b=0$, and suppose that distinct states have distinct observation laws: $\theta\mapsto f_\theta$ is injective on a Borel set $\mathcal T_0$ with $\Pi(\mathcal T_0)=1$.
Then there is a Borel map $\tau:\Z\to\mathcal T$ that carries $P_0$ to $\Pi$ and $\Pihat_A$ to $\Pi(\cdot\mid A)$ for every packet $A$ with $T^*_{|A|}(A)>0$.
It satisfies $g_z=f_{\tau(z)}$ for $P_0$-almost every $z$ and is unique up to $P_0$-null sets.
\end{corollary}

\begin{proof}
Let $\Phi$ be the restriction of $\theta\mapsto f_\theta$ to $\mathcal T_0$.
By the Lusin--Souslin theorem, $\Phi(\mathcal T_0)$ is a Borel subset of $\F$ and $\Phi$ is a Borel isomorphism onto it.
Since $\nu=\nustar$ (Theorem~\ref{thm:fixed}) and $\nustar(\Phi(\mathcal T_0))=1$, $g_z\in\Phi(\mathcal T_0)$ for $P_0$-almost every $z$; let $\tau(z)=\Phi^{-1}(g_z)$ for these $z$ and a fixed point of $\mathcal T$ otherwise.
Then $g_z=f_{\tau(z)}$ almost surely, and $\tau$ carries $P_0$ to the image of $\nustar$ under $\Phi^{-1}$, which is $\Pi$.
For each packet $A$ with $T^*_{|A|}(A)>0$, \eqref{eq:posteriors} gives $\qhat_A(z)=q_A(\tau(z))$ for almost every $z$, so $\tau$ carries $\Pihat_A=(q_A\circ\tau)P_0$ to $q_A\Pi=\Pi(\cdot\mid A)$.

Conversely, let $\tau'$ carry $P_0$ to $\Pi$ and every $\Pihat_A$ with $T^*_{|A|}(A)>0$ to $\Pi(\cdot\mid A)$, and let $Z\sim P_0$.
Then $\E[L_A(g_Z)\mid\tau'(Z)]=L_A(f_{\tau'(Z)})$ almost surely for each such packet, since the true and learned normalizers agree.
For every $x$, the packets $(x)$ and $(x,x)$ have positive likelihood: $T_1^*(x)=1$ and $T_2^*(x,x)\ge1$ by Jensen's inequality.
These packets show that $g_Z(x)$ has conditional variance zero given $\tau'(Z)$, so $g_Z(x)=f_{\tau'(Z)}(x)$ almost surely, for every $x$ in a countable dense set and hence, by continuity, for all $x$.
Since $\tau'(Z)\in\mathcal T_0$ almost surely, $\tau'(Z)=\Phi^{-1}(g_Z)=\tau(Z)$ almost surely.
\end{proof}

The map $\tau$ is unique for a fixed evidence model but need not be injective, because latent coordinates may be unused.
Composing $z\mapsto g_z$ with any transformation of $\Z$ that preserves $P_0$ gives another model with $D_b=0$, so latent coordinates and geometry are not identified.
Without injectivity of $\theta\mapsto f_\theta$, no such map need exist.
For example, let $\Pi$ assign probability $1/2$ to each of two states with identical observation law $M$, and let the learned latent space be a singleton with evidence $g=1$.
The population $\nustar=\delta_1$ is $1$-identified, since matching its first two moments forces $\E_\nu(f(x)-1)^2=0$ for every $x$, and continuity extends this identity from a countable dense set to all of $\X$.
The singleton model fits every overlap exactly, but no deterministic map carries its point-mass prior to $\Pi$.
At exact fit, the coupling of Lemma~\ref{lem:coupling} still gives a fixed Markov kernel $\gamma(\dd\theta\mid z)$ that carries the learned posterior to the true posterior for every packet with positive marginal likelihood under the true model: $f_\theta=g_z$ $\gamma$-almost surely, so $q_A(\theta)=\qhat_A(z)$ under the coupling.

Theorem~\ref{thm:approx} in Section~\ref{app:approx} turns small $h$ into small information error at approximate fit, through the same coupling.

\subsection{Completeness gives identification from pairs of size two}\label{app:completeness}

For $x\in\X$, let $e_x(f)=f(x)$ denote the evaluation function on $\F$.

\begin{proposition}[Completeness implies 2-identification]\label{prop:complete}
Suppose the linear span of $1$ and $\{e_x:x\in\X\}$ is dense in $L^2(\nustar)$.
Then $\nustar$ is $2$-identified.
In particular, every calibrated model with $D_2=0$ satisfies $E_m=0$ for every $m$.
\end{proposition}

\begin{proof}
Let $\nu$ be a barycenter-one law on $\F$ whose moments agree with those of $\nustar$ through degree four.
All inner products among $1,e_x,e_xe_y$ in $L^2(\nustar)$ and $L^2(\nu)$ are moments of degree at most four evaluated at possibly repeated points, for example $\ip{e_xe_y}{e_xe_y}=T_4(x,x,y,y)$.
These agree because the moment functions agree everywhere.

Define $U$ on the span of $1$ and the $e_x$ by $U\bigl(c+\sum_ia_ie_{x_i}\bigr)=c+\sum_ia_ie_{x_i}$, viewed in $L^2(\nu)$.
Equality of moments of degree at most two makes $U$ a well-defined linear isometry, which extends by density to an isometry $U:L^2(\nustar)\to L^2(\nu)$ with $U1=1$ and $Ue_x=e_x$.

\emph{Step 1: $U(e_xe_y)=e_xe_y$.}
Choose $v_n$ in the span with $v_n\to e_xe_y$ in $L^2(\nustar)$.
The quantity $\|v_n-e_xe_y\|^2$ involves only moments through degree four, so it is the same in both spaces: $\|Uv_n-e_xe_y\|_{L^2(\nu)}=\|v_n-e_xe_y\|_{L^2(\nustar)}\to0$.
Since also $Uv_n\to U(e_xe_y)$, the claim follows.

\emph{Step 2: $U(e_xw)=e_xU(w)$ for all $w\in L^2(\nustar)$.}
By Step 1 and linearity this holds for $w$ in the span.
Multiplication by $e_x$ is bounded by $u$ on both spaces, so the identity passes to limits.

\emph{Step 3.} By induction, $U(e_{x_1}\cdots e_{x_n})=e_{x_1}\cdots e_{x_n}U(1)=e_{x_1}\cdots e_{x_n}$, so
$T^*_n(x_1,\ldots,x_n)=\ip{1}{e_{x_1}\cdots e_{x_n}}_{\nustar}=\ip{U1}{U(e_{x_1}\cdots e_{x_n})}_{\nu}=T^\nu_n(x_1,\ldots,x_n)$ for every $n$.
Polynomials in the evaluation functions form a subalgebra of $C(\F)$ that contains the constants and separates points, hence is dense by the Stone--Weierstrass theorem.
Both laws integrate every such polynomial identically, so $\nu=\nustar$.
The final claim follows from Theorem~\ref{thm:fixed}.
\end{proof}

Completeness alone does not give $1$-identification: $\nu_{\mathrm O}$ in \eqref{eq:binary-pair} has two atoms with distinct densities, so its span is complete, yet it shares three moments with a different law.

\begin{example}[Circular observations]\label{ex:vonmises}
Let $\X=(\R/2\pi\mathbb Z)^p$ with uniform $M$, $\Theta$ uniform on the same torus, and $f_\theta(x)=\prod_{j}e^{\kappa_j\cos(x_j-\theta_j)}/I_0(\kappa_j)$, with $\kappa_j>0$ and $I_k$ the modified Bessel function.
The map $\theta\mapsto f_\theta$ is a continuous injection, hence a Borel isomorphism onto its image (Lusin--Souslin), so $L^2(\nustar)\cong L^2(\Pi)$.
If $w\in L^2(\Pi)$ is orthogonal to every $\theta\mapsto f_\theta(x)$, the convolution of $w$ with $f_0$ vanishes, so every Fourier coefficient of $w$ is multiplied by $\prod_jI_{|k_j|}(\kappa_j)/I_0(\kappa_j)>0$ and vanishes.
The span is therefore complete and $\nustar$ is $2$-identified.
The same holds if each observation also reports an independent quality category that scales the concentrations, and, on the observation-law quotient, if some coordinates of $\theta$ do not affect observations.
Identification can be badly conditioned: for $\kappa=0.05$, $I_1(\kappa)/I_0(\kappa)\approx0.025$ and $I_2(\kappa)/I_0(\kappa)\approx3\times10^{-4}$, so the moments that identify the weak coordinate are small \citep{nistbessel}.
\end{example}

\subsection{Fixed groups at approximate fit}\label{app:approx}

At approximate fit, the information error is controlled by the KL divergence between coupled observation laws.
The following bound needs no density regularity.
It also applies to raw evidence relative to the original prior.
Write $\omega_U(t)=t\log(eU/t)$ for $0\le t\le U$, with $\omega_U(0)=0$; it is concave and increasing on $[0,U]$.
The $L^1$ distance between two probability densities bounded by $U$ is at most $\min\{2,2(U-1)\}$, because their minimum integrates to at least $2-U$.

\begin{lemma}[Two scalar inequalities]\label{lem:scalar}
For $t,s\in[0,U]$ and $\delta=|t-s|$,
\[
 \bigl|t\log(U/t)-s\log(U/s)\bigr|\le\omega_U(\delta),\qquad
 \delta\log(U/s)\le\delta\log(U/\delta)+t\log(t/s)-t+s+(t-s)_+ .
\]
\end{lemma}

\begin{proof}
If $s=t+\delta$, the difference $s\log(U/s)-t\log(U/t)=\delta\log(U/s)-t\log(s/t)$ has its first term in $[0,\delta\log(U/\delta)]$ and its second in $[0,\delta]$.
For the second inequality, if $t\le s$ then $\delta\le s$; if $t=s+\delta$, then $\delta\log(\delta/s)\le t\log(t/s)=t\log(t/s)-t+s+\delta$.
\end{proof}

\begin{theorem}[Information error from a coupling]\label{thm:approx}
Let evidence be bounded by $u$ and prior-normalized but possibly uncalibrated, with $c(z)=\int g_z\,\dd M$ and $B_m=\int c^m\,\dd P_0$, and let $\gamma$ be a coupling of $\Pi$ and $P_0$.
If $k=\int f_\theta(x)\log\{f_\theta(x)/g_z(x)\}\,\gamma(\dd\theta,\dd z)M(\dd x)$ is finite, then for every $m\ge1$ the learned posterior exists on the support of $M_m$, and
\begin{equation}\label{eq:approx}
 E_m\le\kappa_m+3\,\omega_{u^m}(d_m),\qquad \kappa_m=mk+\log B_m,
\end{equation}
where
\[
 d_m=\min\Bigl\{2,\,2(u^m-1),\,\sqrt{2\kappa_m},\,\frac{A_m+B_m-1}{B_m}\Bigr\},\qquad
 A_m=\int\|f_\theta-g_z\|_{L^1(M)}\sum_{r=0}^{m-1}c(z)^r\,\gamma(\dd\theta,\dd z).
\]
For calibrated evidence, $\kappa_m=mk$ and $A_m=ma$ with $a=\int\|f_\theta-g_z\|_{L^1(M)}\,\dd\gamma$.
The decoded posterior $\overline\Pi_A(\dd\theta)=\int\gamma(\dd\theta\mid z)\,\qhat_A(z)P_0(\dd z)$ satisfies $\E_{M_m}\KL(\Pi(\cdot\mid A)\,\|\,\overline\Pi_A)\le\kappa_m$.
\end{theorem}

\begin{proof}
On the probability space $\gamma\otimes M^{\otimes m}$, let $p=L_A(f_\theta)$ and $q=L_A(g_z)/B_m$, both bounded by $U=u^m$ because $B_m\ge1$.
Both integrate to one, the second because $\int L_A(g_z)\,M^{\otimes m}(\dd A)=c(z)^m$.
Expanding $\log(p/q)$ over the $m$ observations and integrating the other factors using $\int f_\theta\,\dd M=1$ gives $\KL(p\|q)=mk+\log B_m=\kappa_m$.
The packet marginals are $t=T^*_m$ and $s=\widehat T_m/B_m$, and finite $\KL(p\|q)$ implies $s>0$ wherever $t>0$, so the learned posterior exists on the support of $M_m$.
Given the packet, the conditional densities relative to $\gamma$ are $L_A(f_\theta)/T^*_m(A)$ and $L_A(g_z)/\widehat T_m(A)$.
They depend only on $\theta$ and $z$, respectively.
Their KL divergences from $\gamma$ are therefore $\Istar(A)$ and $\Ihat(A)$.
The chain rule bounds their expected KL divergence under $M_m$ by $\KL(p\|q)=\kappa_m$.
Marginalizing to $\theta$ maps the learned posterior to $\overline\Pi_A$ and cannot increase the divergence.
With $C_p=\int p\log(U/p)\,\dd\gamma$ and $C_q=\int q\log(U/q)\,\dd\gamma$, one has $t\Istar=t\log(U/t)-C_p$ and $s\Ihat=s\log(U/s)-C_q$, so
\[
 t\,(\Ihat-\Istar)=s\log(U/s)-t\log(U/t)-C_q+C_p+(t-s)\Ihat,\qquad0\le\Ihat\le\log(U/s).
\]
By Lemma~\ref{lem:scalar}, the two scalar terms are at most $2\omega_U(|t-s|)+t\log(t/s)-t+s$.
Integrating over $M^{\otimes m}$ and applying Jensen's inequality to $\omega_U$, $\int|C_q-C_p|\le\omega_U(\|p-q\|_1)$, $\|t-s\|_1\le\|p-q\|_1$, and $\int(t\log(t/s)-t+s)=\KL(t\|s)\le\KL(p\|q)$, which gives $E_m\le\kappa_m+3\omega_U(\|p-q\|_1)$.
Finally, $\|p-q\|_1\le\min\{2,2(U-1)\}$, $\|p-q\|_1\le\sqrt{2\kappa_m}$ by Pinsker's inequality, and $\|p-q\|_1\le(A_m+B_m-1)/B_m$.
For the last bound, telescoping the products gives $\int|L_A(f_\theta)-L_A(g_z)|\,\dd M^{\otimes m}\le\|f_\theta-g_z\|_1\sum_{r<m}c(z)^r$, and $\|B_mp-L_A(g)\|_1\le\|p-L_A(g)\|_1+B_m-1$.
\end{proof}

\begin{proposition}[Bounds on the coupled divergence]\label{prop:log-tail}
Let $h=\int\|f_\theta-g_z\|^2_{L^2(M)}\,\dd\gamma$.
If $g\ge\ell>0$, then $k\le h/\ell$.
Without a lower bound, suppose that, for $\gamma$-almost every pair, $g_z(x)=0$ implies $f_\theta(x)=0$ for $M$-almost every $x$, and let
\[
 \lambda_2^2=\int_{g>0}\log^2\frac u{g_z(x)}\,P_0(\dd z)M(\dd x)
\]
be the mean square of $\log(u/g)$.
Then $k\le\omega_u(\min\{\sqrt h,2,2(u-1)\})+\lambda_2\sqrt h$.
\end{proposition}

\begin{proof}
For the first bound, $f\log(f/g)\le f(f/g-1)=(f-g)^2/g+f-g$, and $f-g$ integrates to zero under $\gamma\otimes M$.
For the second, with $\varphi(t)=t\log(t/u)$, $f\log(f/g)=\varphi(f)-\varphi(g)+(f-g)\log(u/g)$ wherever $g>0$, and the support condition removes the points with $g=0$.
By Lemma~\ref{lem:scalar}, $|\varphi(f)-\varphi(g)|\le\omega_u(|f-g|)$, and Jensen's inequality bounds its integral by $\omega_u(a)$.
Here $a\le\sqrt h$, and $a\le\min\{2,2(u-1)\}$ because $\int|f-g|\,\dd M\le\min\{1+c,2u-1-c\}$ and $\int c\,\dd P_0=1$.
The second term is positive only where $f>g$, and Cauchy--Schwarz bounds its integral by $\lambda_2\sqrt h$.
\end{proof}

For calibrated evidence, Theorem~\ref{thm:approx} with $d_m\le\sqrt{2mk}$ gives $E_m\to0$ over packet sizes with $m^3k\to0$, hence with $m^3h\to0$ under a floor.
Without a floor, $d_m\le ma\le m\sqrt h$ gives $E_m\to0$ over packet sizes with $m^2\sqrt h\to0$, for fixed $u$ and $\lambda_2$.
Gaussian evidence, whose log-evidence is quadratic in $z$ under a Gaussian prior, has finite $\lambda_2$ but no floor.
Raw evidence adds the calibration term $\log B_m$ (Appendix~\ref{app:raw-budget}).
Small least-squares regret does not supply the support and tail conditions.

\begin{proposition}[Least squares without a lower bound]\label{prop:ls-no-floor}
Let $\X=[0,1]$ with uniform $M$, let $\Pi$ be uniform on two states with $f_+(x)=2x$ and $f_-(x)=2(1-x)$, and let $\F$ have $\ell=0$, $u=3$, $\alpha=1$, and $L=4$.
Then $\nustar$ is $1$-identified among laws on $\F$.
For $b=1$ and every $0<t\le1/8$, there is a calibrated evidence model in $\F$ with
\[
 h\le13t^2,\qquad D_1^2=2\Delta_{\rm LS}\le576\rho_1^2t^2,\qquad E_2\ge(4t^3-2t^4)(t^{-4}-\log2).
\]
Along these models the regret of the exponential and logistic losses and of anchored InfoNCE diverges.
\end{proposition}

\begin{proof}
\emph{Identification.}
Here $T^*_2(x,y)=1+v(x)v(y)$ with $v(x)=2x-1$.
A law $\nu$ on $\F$ with the same moments through degree two therefore has $\E_\nu\{\int(f-1)\chi\,\dd M\}^2=(\int\chi v\,\dd M)^2$ for every bounded $\chi$.
For $\chi$ orthogonal to $v$ this vanishes, so $f-1=sv$ $\nu$-almost surely for a random scalar $s$, first in $L^2(M)$ and then everywhere by continuity.
Nonnegativity at $x=0$ and $x=1$ gives $|s|\le1$, and the first two moments give $\E s=0$ and $\E s^2=1$.
Hence $s=\pm1$ with probability $1/2$ each, which is $\nustar$.

\emph{Construction.}
Let $\delta=\exp(-t^{-4})$, $c=2(1-\delta)$, and $w=1-2t-\delta/(1-\delta)$, and let $P_0$ put masses $1/2$, $1/2-\delta$, and $\delta$ on three latent states with evidence
\[
 g_+(x)=c\min\bigl\{1,(x-t)_+/w\bigr\},\qquad g_-=\frac{c-g_+}{1-2\delta},\qquad g_0=1 .
\]
Each integrates to one, $\frac12g_++(\frac12-\delta)g_-+\delta g_0=1$, and each is bounded by $3$ with Lipschitz constant at most $4$, so the model is calibrated and lies in $\F$.
Couple the learned state $+$ with $f_+$ and the other two with $f_-$.
Then $\|g_+-f_+\|_\infty\le3t$, $\|g_--f_-\|_\infty\le4t$, and $\|g_0-f_-\|_2^2=1/3$, so $h\le\frac92t^2+8t^2+\delta/3\le13t^2$.
The same coupling and $|gg'-ff'|\le|g-f|\,|g'|+|f|\,|g'-f'|$ give $|\widehat T_2-T^*_2|\le24t$ everywhere.
For $b=1$, $\rhat=\widehat T_2$ and $\rstar=T^*_2$ on the block $(1,1)$, and blocks with an empty side do not contribute, so $D_1^2=\rho_1^2\int(\widehat T_2-T^*_2)^2\,\dd M^{\otimes2}=2\Delta_{\rm LS}\le576\rho_1^2t^2$.

\emph{Information.}
On the event $\mathcal E$ that one observation lies in $[0,t]$ and the other in $[1-t,1]$, $g_+$ vanishes at the first and $g_-$ at the second.
The learned posterior is then the point mass on state $0$, so $\Ihat=\log(1/\delta)=t^{-4}$, whereas $\Istar\le\log2$.
The event has true probability $\int_{\mathcal E}T^*_2=4t^3-2t^4$, which gives the bound on $E_2$.
Its learned probability is $\int_{\mathcal E}\widehat T_2=2t^2\delta$, so by data processing the KL divergence from the true to the learned law of a pair is at least the binary KL divergence between $4t^3-2t^4$ and $2t^2\delta$, which diverges.
For $b=1$, this KL divergence equals $\Delta_{\exp}/\rho_1^2$.
The overlaps on the block lie in $[0,3]$, where $\phi_a''\ge\{a/(3+a)\}\phi_{\exp}''$, so $\Delta_a\ge\{a/(3+a)\}\Delta_{\exp}$, and anchored InfoNCE has $\varepsilon\ge\rho_0\Delta_1$ by Proposition~\ref{prop:nce}.
\end{proof}

\begin{proposition}[Least squares on a segment]\label{prop:ls-segment}
In the setting of Proposition~\ref{prop:ls-no-floor}, let $g_z=1+t(z)v$ with $v(x)=2x-1$, for any prior $P_0$ and measurable $t:\Z\to[-1,1]$ with $\int t\,\dd P_0=0$, and let $\delta=1-\int t^2\,\dd P_0$.
The model is calibrated, has no positive lower bound when $t$ takes the values $\pm1$, and satisfies $D_1^2=2\Delta_{\rm LS}=\rho_1^2\delta^2/9$ and
\[
 E_m\le\frac{m\delta}2+3\,\omega_{2^m}\Bigl(\min\Bigl\{2,\frac{m\delta}2\Bigr\}\Bigr).
\]
Hence $E_m\to0$ whenever $m^2\delta\to0$, that is, for packet sizes $m=o(\Delta_{\rm LS}^{-1/4})$.
\end{proposition}

\begin{proof}
Since $\int t\,\dd P_0=0$, $\widehat T_2=1+(1-\delta)v\otimes v$, against $T^*_2=1+v\otimes v$, and $\int v^2\,\dd M=1/3$, which gives $D_1^2$.
Given $z$, choose the true state $+$ with probability $\{1+t(z)\}/2$.
This couples $\Pi$ and $P_0$, and the conditional mean of $f_\Theta$ given $z$ is $g_z$.
With $\Theta=\pm1$, $\E[|\Theta-t|\mid z]=1-t^2$, so $a=\delta/2$ because $\int|v|\,\dd M=1/2$.
Let $J(t)=\int(1+tv)\log(1+tv)\,\dd M$, which is even and convex with $J'(1)=\int v\log(1+v)\,\dd M=1/2$.
The conditional mean gives $k=\int\{J(1)-J(t)\}\,\dd P_0\le\frac12\int(1-|t|)\,\dd P_0\le\delta/2$.
Theorem~\ref{thm:approx} with $u=2$ and $d_m\le ma$ gives the bound, and $\Delta_{\rm LS}=\rho_1^2\delta^2/18$.
\end{proof}

Propositions~\ref{prop:ls-no-floor} and~\ref{prop:ls-segment} use the same true model, least squares, and $b=1$.
On the segment, learned evidence vanishes at most at the endpoints of $[0,1]$, its root-mean-square log-deficit is $\lambda_2\le\sqrt2$, and small regret gives recovery far beyond $2b$.
The ramps of Proposition~\ref{prop:ls-no-floor} instead vanish where the true densities do not, so $k=\infty$ for every coupling.
They give the rare pairs in $\mathcal E$ total probability $2t^2e^{-t^{-4}}$, against $4t^3-2t^4$ under the truth.
Least squares penalizes the vanishing absolute error.
The exponential and logistic losses instead penalize the logarithmic discrepancy.

\subsection{Growing groups: recovering the information functional}\label{app:no-floor}

Larger training packets can determine information even when no fixed group size identifies $\nustar$.
The likelihood weights the logarithm, so information depends on $\phi(t)=t\log t$, with $\phi(0)=0$.
Continuity at zero removes the need for a density floor.
The results also require none of the regularity in Section~\ref{app:setting}.
They apply up to twice the training packet size on any observation space and beyond it on finite alphabets, including the single-cell simulator.

\paragraph{Setting.}
Here $\X$ is any standard Borel space and $M$ the marginal law of one observation.
The true observation densities satisfy $0\le f_\theta\le u$ and $\int f_\theta\,\dd M=1$.
Learned evidence is jointly measurable with $0\le g_z\le u$ and the prior normalization \eqref{eq:prior-normalization}, and its normalizers $\widehat T_j$ are positive wherever $T^*_j$ is, for $1\le j\le b$, so that the learned overlaps and $D_b$ are defined.
Moment identities now hold $M^{\otimes n}$-almost everywhere.
The information of a packet with $T^\zeta_m(A)>0$ is $N^\zeta(A)/T^\zeta_m(A)-\log T^\zeta_m(A)$, with the numerator
\begin{equation}\label{eq:tlogt-numerator}
 N^\zeta(A)=\int L_A(f)\log L_A(f)\,\zeta(\dd f)=\sum_{i=1}^m\int\prod_{j\ne i}f(x_j)\,\phi\bigl(f(x_i)\bigr)\,\zeta(\dd f),
\end{equation}
where $\zeta$ is the law of the densities under either model.
Lemma~\ref{lem:exact-fit} holds almost everywhere with the same proof, and the exact-fit part of Proposition~\ref{prop:calibration} uses no density bounds or regularity, so exact fit again forces calibration.

On a finite alphabet $\{1,\ldots,d\}$ with weights $w_i=M(\{i\})>0$, a density $f$ corresponds to the point $y$ of the probability simplex $\mathcal S_d$ with coordinates $y_i=w_if(i)$, the probabilities of the $d$ observation values.
Given $y$, a sequence with counts $\kappa$ has probability $y^\kappa=\prod_iy_i^{\kappa_i}$, and under a law $\zeta$ of $y$ it has probability $T^\zeta(\kappa)=\int y^\kappa\,\zeta(\dd y)$; these are the moments in probability coordinates.
The likelihood differs from $L_A(f)$ by $\prod_iw_i^{\kappa_i}$.
This factor is independent of the state, so posteriors and information are unchanged.

\begin{lemma}[Polynomial approximation of $t\log t$]\label{lem:tlogt}
For every $k\ge1$ there is a polynomial $\mathcal P_k$ of degree $k$ with $\sup_{0\le s\le1}|s\log s-\mathcal P_k(s)|\le1/\{2k(k+1)\}$.
For $U>0$, the polynomial $U\mathcal P_k(t/U)+t\log U$ approximates $t\log t$ on $[0,U]$ to within $U/\{2k(k+1)\}$.
\end{lemma}

\begin{proof}
Write $s=(1+\cos v)/2=\cos^2(v/2)$, so that $s\log s=(1+\cos v)\log|\cos(v/2)|$.
The function $\log|\cos(v/2)|$ is integrable with Fourier series $-\log2+\sum_{j\ge1}(-1)^{j+1}\cos(jv)/j$, and multiplying by the trigonometric polynomial $1+\cos v$ convolves its coefficients with finitely many terms.
The coefficient of $\cos(jv)$ for $j\ge2$ is $(-1)^j/\{j(j^2-1)\}$.
The coefficients are absolutely summable.
The series therefore converges uniformly to the continuous function $s\log s$, and gives its Chebyshev expansion in $\cos v=2s-1$.
Truncating after degree $k$ leaves at most
$\sum_{j>k}1/\{(j-1)j(j+1)\}=1/\{2k(k+1)\}$, by telescoping $1/\{(j-1)j(j+1)\}=\tfrac12[1/\{(j-1)j\}-1/\{j(j+1)\}]$.
For general $U$, $t\log t=U(t/U)\log(t/U)+t\log U$, and the last term is linear.
\end{proof}

\begin{theorem}[Growing-group recovery]\label{thm:no-floor}
Suppose $D_b=0$.
For integers $m,k\ge1$ with $m-1+k\le2b$,
\begin{equation}\label{eq:no-floor}
 E_m\le\frac{m\,u}{k(k+1)} .
\end{equation}
On a finite alphabet of $d$ values, also $E_m\le md/\{k(k+1)\}$, and every packet with counts $\kappa$ and $T^*(\kappa)>0$ satisfies
\begin{equation}\label{eq:no-floor-packet}
 \bigl|\Ihat(\kappa)-\Istar(\kappa)\bigr|\le\frac{1}{k(k+1)}\sum_{i:\,\kappa_i\ge1}\frac{\kappa_i}{\pi_i(\kappa)},
\end{equation}
where $\pi_i(\kappa)=T^*(\kappa)/T^*(\kappa-e_i)$ is the true predictive probability that one more observation equals $i$, given the packet with one such observation removed.
\end{theorem}

Taking $k=2b-m+1$ gives $E_m\le mu/\{(2b-m+1)(2b-m+2)\}$, the bound of Section~\ref{sec:theory}.
No identification is required.

\begin{proof}
Exact fit gives calibration and $\widehat T_n=T^*_n$ for $n\le2b$.
For $m\le2b$ the normalizers in the information therefore cancel, $T^*_m(A)\{\Ihat(A)-\Istar(A)\}=N^\nu(A)-N^{\nustar}(A)$, and
$E_m=\|N^\nu-N^{\nustar}\|_{L^1(M^{\otimes m})}$.
Where $T^*_m(A)=0$, both numerators vanish.

\emph{Finite alphabets.}
Let $P(t)=u\mathcal P_k(t/u)+t\log u$, which by Lemma~\ref{lem:tlogt} approximates $\phi$ on $[0,u]$ to within $u/\{2k(k+1)\}$.
Replacing $\phi$ by $P$ in \eqref{eq:tlogt-numerator} gives moments of degree at most $m-1+k\le2b$, evaluated with the $i$th observation repeated.
With positive weights, equality almost everywhere is equality everywhere, so the replaced numerators of the two laws coincide.
For either law, the replacement changes $N^\zeta(A)$ by at most $u\sum_iT_{m-1}(A\setminus x_i)/\{2k(k+1)\}$, whose integral over $M^{\otimes m}$ is $mu/\{2k(k+1)\}$ by calibration.
This proves \eqref{eq:no-floor}.
In probability coordinates, the same argument with $\mathcal P_k$ on $[0,1]$ changes the numerator of a packet with counts $\kappa$ by at most $\sum_i\kappa_iT^\zeta(\kappa-e_i)/\{2k(k+1)\}$, and $T^\nu(\kappa-e_i)=T^*(\kappa-e_i)$.
Dividing by $T^*(\kappa)$ gives \eqref{eq:no-floor-packet}.
Over the $d^m$ sequences of length $m$, $\kappa_iT^*(\kappa-e_i)$ sums to $m$ for each $i$: writing $\kappa_i$ as a sum over the positions that hold $i$, each position contributes the total probability of the sequences of length $m-1$.
Hence $E_m\le md/\{k(k+1)\}$.

\emph{General observation spaces.}
Choose nested finite partitions $\mathcal D_1,\mathcal D_2,\ldots$ of $\X$ into cells of positive mass that generate its $\sigma$-algebra up to null sets; they exist because $\X$ is standard Borel.
Replacing each density by its cell averages, $f^{(q)}=\E_M[f\mid\mathcal D_q]$, preserves both normalizations and the bound $u$.
The coarsened moments are the cell averages of the original ones, so they still agree through degree $2b$.
The coarsened models live on the finite alphabet of cells, so their numerators satisfy $\|N^{\nu,(q)}-N^{\nustar,(q)}\|_{L^1(M^{\otimes m})}\le mu/\{k(k+1)\}$.
As $q\to\infty$, $f^{(q)}_\theta\to f_\theta$ in $L^1(\Pi\otimes M)$ by martingale convergence, and likewise for the learned evidence.
Products of factors bounded by $u$ telescope, so $L_A(f^{(q)})\to L_A(f)$ in $L^1$ of the latent and $M^{\otimes m}$.
Since $\phi$ is uniformly continuous on $[0,u^m]$, $N^{\zeta,(q)}\to N^\zeta$ in $L^1(M^{\otimes m})$ for both laws, which proves \eqref{eq:no-floor}.
The partitions avoid evaluating an almost-everywhere moment identity on the null set of repeated observations.
\end{proof}

\paragraph{Finite alphabets beyond twice the training size.}
Finite-alphabet sampling suppresses the higher moments left unmatched by exact fit.
Exact fit also prevents learned packet probabilities from falling too far below the true ones.
The suppression bound uses the classical Dirichlet--multinomial spectrum of \citet{khare2009}, Proposition 4.12, and its beta-binomial specialization \citep{diaconis2008}.
We use this established spectrum to derive an information bound.
For a count vector $\kappa$ with $|\kappa|=m$, write $\mathrm{Mult}_\kappa(y)=c_\kappa y^\kappa$, with $c_\kappa=m!/\prod_i\kappa_i!$, for the multinomial probability of $\kappa$ in $m$ draws from $y$, and $\mathcal B_m\sigma$ for the signed count law $\kappa\mapsto\int\mathrm{Mult}_\kappa\,\dd\sigma$ of a finite signed measure $\sigma$ on $\mathcal S_d$.
For integers $m\ge1$ and $q\ge0$, define
\begin{equation}\label{eq:spectral-remainder}
 S_{d,m,q}=\Bigl(\sum_{j=q+1}^m\beta_{m,j}\binom{d+2j-1}{d-1}\Bigr)^{1/2},\qquad
 \beta_{m,j}=\prod_{r=1}^j\frac{m-r+1}{m+d/2+r-1},
\end{equation}
so that $S_{d,m,q}=0$ for $q\ge m$, and set $S_{d,0,q}=0$.
For $q<m$, the proof below gives the closed form $S_{d,m,q}\le\{m\binom{d+2m-1}{d-1}\}^{1/2}\exp[-(q+1)^2/\{2(m+d/4)\}]$.

\begin{lemma}[Suppression of unmatched moments]\label{lem:multinomial-spectrum}
If $\sigma$ annihilates every polynomial of degree at most $q$ and $V=|\sigma|(\mathcal S_d)$ is its total variation norm, then
$\|\mathcal B_m\sigma\|_1\le V S_{d,m,q}$.
\end{lemma}

\begin{proof}
Introduce, for the analysis only, the auxiliary law $\pi_{1/2}=\mathrm{Dirichlet}(1/2,\ldots,1/2)$ and its count law $Q_m=\mathcal B_m\pi_{1/2}$.
The sampling operator and the auxiliary posterior-expectation operator are adjoint and preserve polynomial degree.
The classical spectrum gives the squared sampling singular values $\beta_{m,j}$, $0\le j\le m$.
For an orthonormal basis $p_{j,a}$ of the simplex polynomials of exact degree $j$ in $L^2(\pi_{1/2})$, finite Parseval on the count space therefore gives
\begin{equation}\label{eq:spectral-parseval}
 \sum_\kappa\frac{[(\mathcal B_m\sigma)(\kappa)]^2}{Q_m(\kappa)}
 =\sum_{j=q+1}^m\beta_{m,j}\sum_a\left(\int p_{j,a}\,\dd\sigma\right)^2.
\end{equation}
The identity also holds for atomic or singular $\sigma$.
There are finitely many counts, $Q_m(\kappa)>0$, and each integrand is a bounded polynomial.

Under the square-coordinate map from the sphere to the simplex, $\pi_{1/2}$ is the image of uniform sphere measure, and exact-degree-$j$ simplex polynomials correspond to sign-invariant spherical harmonics of degree $2j$.
The diagonal projection kernel is at most the dimension of the full harmonic space, hence at most $\binom{d+2j-1}{d-1}$.
Consequently $\sum_a(\int p_{j,a}\,\dd\sigma)^2\le V^2\binom{d+2j-1}{d-1}$, and Cauchy--Schwarz under $Q_m$ gives $\|\mathcal B_m\sigma\|_1\le VS_{d,m,q}$.
When $q\ge m$, every count probability is a polynomial of degree $m\le q$ and is annihilated.
For the closed form, $\beta_{m,j}\le\exp[-j^2/(m+d/4)]$: with $\bar m=m+d/4$ and $a_r=r-1+d/4$, write each factor as $(\bar m-a_r)/(\bar m+a_r)$ and use
$\log[(\bar m-a_r)/(\bar m+a_r)]\le-2a_r/\bar m$; summing and using $d\ge2$ yields the exponent.
Bounding the at most $m$ terms of \eqref{eq:spectral-remainder} by the largest, with $j=q+1$ in the exponent and $j=m$ in the binomial, completes the proof.
\end{proof}

\begin{lemma}[Packet probabilities beyond the matched degree]\label{lem:power}
Suppose two laws of $y$ have the same moments through degree $n\ge d$, and let $m>n$.
Then every count vector $\kappa$ with $|\kappa|=m$ satisfies $T^\nu(\kappa)\ge T^*(\kappa)^{m/(n-d+1)}$ and $T^*(\kappa)\ge T^\nu(\kappa)^{m/(n-d+1)}$.
Consequently, with $\widehat M_m$ the learned law of a packet of size $m$ and $v_m$ its total variation distance from $M_m$,
\begin{equation}\label{eq:power-kl}
 \KL\bigl(M_m\,\|\,\widehat M_m\bigr)\le v_m\Bigl[1+\Bigl(\frac{m}{n-d+1}-1\Bigr)\log\frac{d^m}{v_m}\Bigr].
\end{equation}
\end{lemma}

\begin{proof}
Let $r=n-d+1$ and $a_i=\lceil r\kappa_i/m\rceil$.
Then $a\le\kappa$ and $(m/r)a\ge\kappa$ coordinatewise, and $|a|\le n$: if $s\le d$ coordinates of $\kappa$ are positive, $|a|<r+s\le n+1$.
Since $y_i\in[0,1]$, $y^a\ge y^\kappa\ge(y^a)^{m/r}$.
Jensen's inequality and equality of the moments of degree $|a|\le n$ give
$T^\nu(\kappa)\ge\int(y^a)^{m/r}\,\nu(\dd y)\ge T^\nu(a)^{m/r}=T^*(a)^{m/r}\ge T^*(\kappa)^{m/r}$, and symmetrically.
For \eqref{eq:power-kl}, let $T$ and $S$ be the true and learned probabilities of one sequence and $\delta=T-S$.
Where $T>S$, $S\log(T/S)\le\delta$ and $\log(T/S)\le(m/r-1)\log(1/T)\le(m/r-1)\log(1/\delta)$, so $T\log(T/S)\le\delta[1+(m/r-1)\log(1/\delta)]$.
Terms with $T\le S$ are nonpositive.
The positive differences sum to $v_m$ over at most $d^m$ sequences, and Jensen's inequality for the concave function $\delta\log(1/\delta)$ gives \eqref{eq:power-kl}.
\end{proof}

\begin{theorem}[Finite-alphabet recovery beyond twice the training size]\label{thm:finite-alphabet}
On a finite alphabet of $d\le2b$ values, suppose $D_b=0$.
For every $m\ge1$ and $1\le k\le2b$,
\begin{equation}\label{eq:spectral-information}
 E_m\le\frac{md}{k(k+1)}+2md\,\|\mathcal P_k\|_\infty S_{d,m-1,2b-k}+\KL\bigl(M_m\,\|\,\widehat M_m\bigr)+2\eta_m\log\frac{ed^m}{\eta_m},
\end{equation}
where $\|\mathcal P_k\|_\infty\le1/e+1/\{2k(k+1)\}$ is the supremum on $[0,1]$ and $\eta_m=\|\widehat T_m-T^*_m\|_{L^1(M^{\otimes m})}$.
The last two terms vanish for $m\le2b$.
For $m>2b$, $\eta_m\le2\min\{1,S_{d,m,2b}\}$, and Lemma~\ref{lem:power} with $n=2b$ and $v_m=\eta_m/2$ bounds the KL divergence.
In particular, as $b\to\infty$ with $d$ fixed, $E_{m(b)}\to0$ whenever $m(b)\log(m(b)+1)=o(b^2)$.
\end{theorem}

\begin{proof}
Exact fit gives calibration and equal moments through degree $2b$.
Push $\nu-\nustar$ to the probability simplex and call the resulting signed measure $\sigma$; it annihilates polynomials of degree at most $2b$ and has total variation norm at most two.
We work in probability coordinates, where sequence probabilities are at most one.

\emph{Numerators.}
All sequences with the same counts $\kappa$ have the same numerator, and there are $c_\kappa$ of them.
The identity $\kappa_i\,\mathrm{Mult}_\kappa(y)=m\,y_i\,\mathrm{Mult}_{\kappa-e_i}(y)$ gives
$c_\kappa N^\zeta(\kappa)=m\sum_i\int\mathrm{Mult}_{\kappa-e_i}(y)\,\phi(y_i)\,\zeta(\dd y)$.
Replacing $\phi$ by $\mathcal P_k$ changes this by at most $md/\{2k(k+1)\}$ in $L^1$ over counts, for each law.
The difference of the two replaced numerators is $m\sum_i(\mathcal B_{m-1}\sigma_i)(\kappa-e_i)$ with $\dd\sigma_i=\mathcal P_k(y_i)\,\dd\sigma$.
Each $\sigma_i$ annihilates polynomials of degree at most $2b-k$ and has total variation at most $2\|\mathcal P_k\|_\infty$, so Lemma~\ref{lem:multinomial-spectrum} bounds the $L^1$ norm of this difference by $2md\|\mathcal P_k\|_\infty S_{d,m-1,2b-k}$.
The $L^1$ norm of the numerator difference over sequences equals its norm over counts.

\emph{Normalizers.}
For one sequence, write $T$ and $S$ for its true and learned probabilities and $\delta=|T-S|$.
In probability coordinates $T\Istar=N^{\nustar}-\phi(T)$ and $S\Ihat=N^\nu-\phi(S)$, so
\[
 T(\Ihat-\Istar)=N^\nu-N^{\nustar}+\phi(T)-\phi(S)+(T-S)\Ihat,\qquad 0\le\Ihat\le\log(1/S).
\]
By Lemma~\ref{lem:scalar} with $U=1$, $|\phi(T)-\phi(S)|\le\delta\log(1/\delta)+\delta$ and $\delta\log(1/S)\le\delta\log(1/\delta)+T\log(T/S)-T+S+(T-S)_+$.
Summing over the $d^m$ sequences, and applying Jensen's inequality to $\delta\log(1/\delta)$, bounds the normalizer terms by $2\eta_m\log(ed^m/\eta_m)+\KL(M_m\|\widehat M_m)$, because both laws have total mass one.
For $m\le2b$ these terms vanish.
For $m>2b$, the difference of the count laws is $\mathcal B_m\sigma$, so Lemma~\ref{lem:multinomial-spectrum} gives $\eta_m\le2S_{d,m,2b}$, and Lemma~\ref{lem:power} applies because $2b\ge d$.
This proves \eqref{eq:spectral-information}.

\emph{The limit.}
Take $k=b$.
The first term is $O(m/b^2)$.
For $m\le b$ the spectral term vanishes by degree.
Otherwise, by the closed form, the logarithm of the spectral term is at most $O(\log m)-(b+1)^2/(2m+d/2)$, which tends to $-\infty$ under the horizon condition, since then $b^2/m$ dominates $\log m$.
The same holds for $S_{d,m,2b}$ when $m>2b$, and the normalizer terms are then at most a polynomial in $m$ times $S_{d,m,2b}\log(1/S_{d,m,2b})$, which also vanishes.
\end{proof}

The auxiliary Dirichlet law is used only in the proof.
Both the true and learned priors are retained.
Small predictive probabilities can make \eqref{eq:no-floor-packet} large for individual packets, but those packets are correspondingly rare.
A density floor would exclude them.
The rate in Theorem~\ref{thm:no-floor} is polynomial in $2b-m$; on finite alphabets, Theorem~\ref{thm:finite-alphabet} also covers sizes near and beyond $2b$.
Both theorems are exact-fit statements.
At approximate fit, normalizers no longer cancel.
The error depends on how far learned packet probabilities fall below the true ones.
Least squares does not control this discrepancy (Proposition~\ref{prop:ls-no-floor}).

\subsection{Overlap fit enforces calibration}\label{app:calibration}

The recovery theorems assume calibrated evidence.
For any evidence model, calibrated or not, define the calibration defect
\[
 c(z)=\int g_z\,\dd M,\qquad v=\int(c-1)^2\,\dd P_0 .
\]

\begin{proposition}[Calibration from the singleton block]\label{prop:calibration}
$v\le D_b/\rho_1$.
For an objective with constant $C(\cdot)$ in Proposition~\ref{prop:bregman} or~\ref{prop:nce}, $v\le\sqrt{C(u)\Delta}/\rho_1$.
In particular, $D_b=0$ forces $\int g_z\,\dd M=1$ for $P_0$-almost every $z$.
\end{proposition}

\begin{proof}
By \eqref{eq:prior-normalization}, $\widehat T_1=1$, so on the block $(1,1)$ the learned overlap is $\rhat(x,y)=\int g_z(x)g_z(y)P_0(\dd z)$ and the block weight relative to $M\otimes M$ is $\rho_1^2$.
Integrating, $\iint\rhat\,\dd M\,\dd M=\int c^2\,\dd P_0=1+v$, because $\int c\,\dd P_0=1$, while $\iint\rstar\,\dd M\,\dd M=1$.
Hence $v\le\|\rhat_{11}-r_{*,11}\|_{L^1(M\otimes M)}\le\delta_{11}\le D_b/\rho_1$.
Both overlaps on this block are at most $u$, so restricting the Bregman expectation to it gives $\rho_1^2\delta_{11}^2\le C(u)\Delta$, which is the second bound.
\end{proof}

Raw evidence already lies in $\F_0$, so exact fit gives calibration: $g_z\in\F$ for $P_0$-almost every $z$.
Theorems~\ref{thm:fixed}, \ref{thm:no-floor}, and~\ref{thm:finite-alphabet} then apply without further assumptions.
At approximate fit, the defect is small in $L^2(P_0)$.
Long products can nevertheless amplify rare miscalibrated regions.
The next bounds quantify this effect on the original report.

\subsection{Imperfect calibration and the original information report}\label{app:raw-budget}

Calibration is more than a choice of score scale.
A raw model obeys prior normalization but may have calibration mass $c(z)=\int g_z\,\dd M\ne1$.
Theorem~\ref{thm:approx} directly bounds the error of the \emph{raw posterior relative to its original prior}, without a density floor.
Calibration contributes through the mass moments $B_m=\int c^m\,\dd P_0$.
The bound contains $\log B_m$, and Cauchy--Schwarz gives $A_m\le\sqrt h\sum_{r<m}B_{2r}^{1/2}$.
We bound these moments, construct the coupling for raw evidence, and show how packet size affects the error.

\paragraph{What training controls.}
Since $\int c\,\dd P_0=1$, the calibration defect is $v=\int(c-1)^2\,\dd P_0=B_2-1$, which Proposition~\ref{prop:calibration} bounds by the overlap error.
More generally, $0\le B_n-1=\int(\widehat T_n-T^*_n)\,\dd M^{\otimes n}\le\eta_n$, and Lemma~\ref{lem:trim} controls $\eta_n$ for $n\le2b$.
For every $m\ge2$, Taylor's theorem for $c^m$ around one, with $c\le u$ and a linear term that integrates to zero, gives
\[
 \log B_m\le\log\bigl\{1+\tfrac12m(m-1)u^{m-2}v\bigr\}.
\]
Beyond $2b$, this is all that $v$ controls, and its constant grows exponentially with $m$.

\paragraph{The coupling for raw evidence.}
A barycenter-one law on $\F_0$ whose second moment function equals $T^*_2$ is calibrated, because $\int c\,\dd P_0=1$ and $\int c^2\,\dd P_0=\int T^*_2\,\dd M^{\otimes2}=1$ force $c=1$ almost surely.
Hence, if $\nustar$ is $b$-identified among laws on $\F$, it is also the only barycenter-one law on $\F_0$ with its moments through degree $2b$.
Apply the proof of Lemma~\ref{lem:modulus} on the compact class $\F_0$.
It gives a modulus $H^{\rm raw}_{*,b}$ with $h\le H^{\rm raw}_{*,b}(\bar\eta_b)$ for raw learners.
Lemma~\ref{lem:coupling} lifts the optimal coupling to the original priors.
No enlarged class of repaired densities is needed.

\paragraph{Why the packet size matters.}
Take uninformative observations under the true model and a uniform learned prior on $[0,1]$.
Fix $\bar g>1$, and let $g_z(x)=\bar g$ on a latent set of mass $\epsilon$, and $g_z(x)=\underline g_\epsilon=(1-\bar g\epsilon)/(1-\epsilon)$ elsewhere, independently of $x$.
This is prior-normalized and obeys fixed positive density bounds for small $\epsilon$.
Its defect is $v=(\bar g-1)^2\epsilon/(1-\epsilon)$.
Since the normalized evidence $g_z/c(z)$ is identically one, the entire error budget $\kappa_m=mk+\log B_m$ comes from calibration.
After $m$ observations, the raw posterior mass on the rare set is
\[
 \varpi_{\epsilon,m}=\frac{\epsilon\bar g^m}{\epsilon\bar g^m+(1-\epsilon)\underline g_\epsilon^m}.
\]
The reported information is $\KL(\mathrm{Bern}(\varpi_{\epsilon,m})\|\mathrm{Bern}(\epsilon))$, while true information is zero.
Taking $\epsilon=\bar g^{-m}$ gives $\varpi_{\epsilon,m}\to1/2$ and $E_m/\log(1/v)\to1/2$, although every fixed-order overlap tends to one as $\epsilon\to0$.
Here $\kappa_m\to\log2$, whereas $v\to0$.
Thus short-group regret and average calibration defect can vanish while errors grow on longer packets.
\section{Controlled studies: protocol}\label{app:controlled}

All three studies use uniform circular states with von Mises observations.
The true posterior is therefore von Mises or a product of von Mises distributions.
We compute true information from this posterior, independently of the learned model.
Learned posteriors and information are integrated numerically.
Evaluation packets are nested prefixes of long observation sequences, so a packet of size $m$ extends the packet of size $m/2$.
The size-two and two-factor studies use fresh evaluation packets.
The generic-evidence study reuses the loss comparison's evaluation packets (Appendix~\ref{app:controlled-support}).
The two studies are therefore matched comparisons, not independent replications.

\paragraph{Training on pairs (Figure~\ref{fig:controlled}a).}
The state is $\Theta$ uniform on the circle and each observation is $y=\Theta+\epsilon$ modulo $2\pi$, with $\epsilon$ von Mises with concentration 2.
The model receives one of three inputs: $t=y/\pi$ itself; a smoothly warped $t+0.45\sin(\pi t)/\pi$, whose derivative lies in $[0.55,1.45]$; or the warped value together with two independent uniform coordinates, mixed by a fixed invertible $3\times3$ matrix.
We supply the circle as latent space.
A network with two hidden layers of 64 units maps the input to 12 coefficients of a periodic cubic spline, which is the observation's log-evidence on the circle (about 5,000 parameters).
Each training row is one state with two packets whose sizes are independent and uniform on $\{0,1,2\}$.
The empty packet anchors InfoNCE, which uses 127 negatives.
We add a calibration penalty on single observations and a small roughness penalty.
We train for 12,000 updates (16,000 with nuisance inputs) on pools of about one million rows.
Checkpoints are chosen by held-out contrastive loss, except for the warped input, for which we use the final state.
We evaluate on 1,024 fresh packets of up to 16,384 observations (Table~\ref{tab:size-two}).
Selection used only held-out observations.
For direct inputs, candidates comprised three initializations and a random two-axis model.
For nuisance inputs, they comprised three initializations sharing one training set.
Architecture development, including the periodic splines, used true-information diagnostics.

\begin{table}[ht]
\centering\small
\caption{\textbf{Training on pairs of size two}: mean information and error at 16,384 observations (nats).}
\label{tab:size-two}
\begin{tabular}{@{}lrrrr@{}}
\toprule
Input & Updates & True & Reported & Error \\
\midrule
 Direct & 12,000 & 5.438 & 5.434 & 0.0249 \\
Smooth warp & 12,000 & 5.438 & 5.439 & 0.0230 \\
Warp + two nuisance inputs & 16,000 & 5.438 & 5.430 & 0.0312 \\
\bottomrule
\end{tabular}
\end{table}

\paragraph{Two latent factors (Figure~\ref{fig:controlled}b).}
Two independent uniform circular states generate two-dimensional observations, each coordinate perturbed by von Mises noise with concentrations $(2,2)$ (two strong signals) or $(2,0)$ (one signal and one coordinate without effect).
A network with two hidden layers of 128 units maps each observation to 12 periodic spline coefficients for each of two supplied circular latent coordinates, with a uniform product prior.
We train with InfoNCE and 127 negatives on packets that are empty with probability $1/3$ and otherwise uniform on $1,\ldots,128$, for 16,000 updates with a decreasing learning rate and a moving average.
Model selection uses only held-out observations, scoring each candidate on packets of up to 2,048 observations with each subset of latent coordinates switched off.
For the one-signal population, the selected model has one coordinate switched off.
We evaluate on 512 fresh packets of up to 16,384 observations.
At that size, true mean information is 5.4 and 10.9 nats.
Across packets, the standard deviation is below 0.004 nats and the mean absolute deviation is at most 0.0027 nats.

\subsection{Generic evidence and a recurrent comparison}\label{app:recurrent-comparison}

\begin{figure}[ht]
\centering
\includegraphics{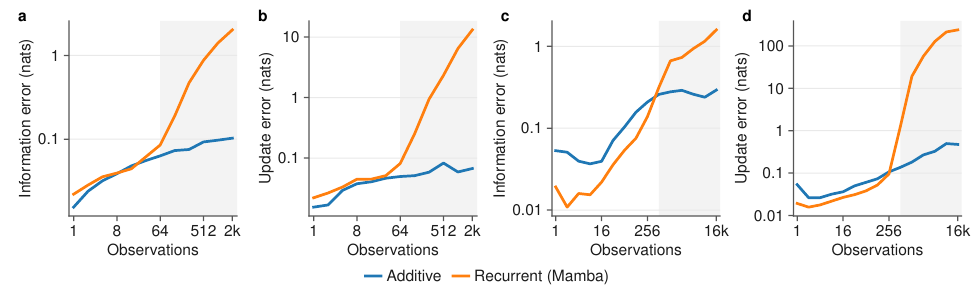}%
\caption{\textbf{Generic evidence and recurrent posteriors.}
Additive evidence and a recurrent (Mamba) encoder use the same exponential overlap objective and paired packet draws.
(a, b) The quality population, trained on packets of at most 64 observations for 2.048 million updates.
(c, d) The weak population, trained on packets of at most 512 for 1.024 million updates.
Information error (a, c) is the mean absolute error of the posterior-to-prior KL; update error (b, d) compares the posterior-to-posterior KL between a packet and its first half with its true value.
Curves show terminal models on 256 packets per population; gray shading marks packet sizes beyond the largest training packet.}
\label{fig:recurrent-comparison}
\end{figure}

\paragraph{Populations and training.}
The \emph{quality} population has two uniform circular states.
For each observation, quality $q\in\{0.15,0.75,2.5\}$ is drawn with probabilities $(0.3,0.4,0.3)$, independently of the state and of other quality draws.
Conditional on the state and $q$, the two angles are drawn independently with von Mises concentration $2q$.
The model receives both angles and $q$.
Packets of equal size therefore carry different information.
The \emph{weak} population has concentrations 2 and 0.05 and no quality variable.
The latent space is $[-1,1]^2$ with a uniform prior, and nothing else is supplied.
An observation network (128, 128, 32 units) and a latent network (64, 64, 32 units) give $\log g_z(x)=a(x)^\top\Psi(z)$ up to normalization, and posteriors and overlaps are computed by quadrature.
The additive model enforces the evidence monoid law~\eqref{eq:evidence-composition} by summing the 32 coefficients over observations.
The recurrent model replaces summation with a Mamba-1 block of state dimension 16 \citep{gu2023mamba}.
A linear readout gives coefficients after each prefix; the empty prefix uses the prior.
It has about 38,000 parameters, against about 28,000 for the additive model.
Both models use exponential overlap matching with 127 negatives and calibration penalties.
We average over all anchor prefixes.
The pooled-posterior identity computes the negative term exactly over packet lengths (Proposition~\ref{prop:pooled}).
Packet sizes are empty with probability $1/3$ and otherwise have probability proportional to $1/j$ up to 64 (quality) or 512 (weak), which is also the largest packet used for selection.
Training runs for 2.048 million (quality) and 1.024 million (weak) updates.
We select the moving-average state that minimizes the held-out objective.
We evaluate both architectures on the same 256 packets of up to 32 times the largest training packet.
Update error is the absolute difference between $\KL(\Pihat_A\|\Pihat_{A'})$ and $\KL(\Pi(\cdot\mid A)\|\Pi(\cdot\mid A'))$, where $A'$ is the first half of $A$.
Figure~\ref{fig:controlled}c shows the terminal models' information error on quality, and Figure~\ref{fig:recurrent-comparison} compares both architectures on both populations.
Full error curves were saved for the terminal models; Table~\ref{tab:composition} also lists the models selected by held-out loss.

\paragraph{Results and interpretation.}
On quality, the recurrent encoder fits short packets comparably but reaches an information error of 2.023 nats at 2,048 observations, against 0.103 for additive evidence.
Its posterior updates are less accurate (13.2 against 0.067 nats), and its posterior depends on observation order: reversing or shuffling a packet moves it by total variation 0.72 and 0.69 on average.
On weak, the recurrent encoder is more accurate on short packets, but this advantage reverses beyond the training sizes: at 16,384 observations, its information error is 1.590 against 0.292 nats, and its update error is 239.9 against 0.473 nats (Figure~\ref{fig:recurrent-comparison}).
Thus fitting overlaps on short packets with normalized posteriors need not produce a composable representation.
The comparison does not isolate the cause of the recurrent model's failure: its order sensitivity and length generalization may both contribute.

At 2,048 observations on quality, true information has mean absolute deviation 0.020 nats across packets.
The terminal additive model's within-size rank correlation is 0.20.

\begin{table}[ht]
\centering\small
\caption{\textbf{Generic evidence and recurrent posteriors}: information and update error (nats) at the largest evaluated packet.}
\label{tab:composition}
\begin{tabular}{@{}llllrrr@{}}
\toprule
Population & Packet & Encoder & State & Updates & Information & Update \\
\midrule
 Quality & 2,048 & Additive & selected & 784k & 0.116 & 0.035 \\
Quality & 2,048 & Additive & terminal & 2,048k & 0.103 & 0.067 \\
Quality & 2,048 & Recurrent (Mamba) & selected & 895k & 2.269 & 16.269 \\
Quality & 2,048 & Recurrent (Mamba) & terminal & 2,048k & 2.023 & 13.152 \\
Weak & 16,384 & Additive & selected & 1,019k & 0.320 & 0.456 \\
Weak & 16,384 & Additive & terminal & 1,024k & 0.292 & 0.473 \\
Weak & 16,384 & Recurrent (Mamba) & selected & 1,014k & 1.621 & 237.521 \\
Weak & 16,384 & Recurrent (Mamba) & terminal & 1,024k & 1.590 & 239.916 \\
\bottomrule
\end{tabular}
\end{table}

\subsection{Supporting comparisons with generic evidence}\label{app:controlled-support}

These studies vary the loss, supervision, and training packet-size law.
Both learn observation and latent feature maps under a uniform prior on $[-1,1]^2$, without a supplied circle or factorization.
Their architectures, training budgets, and evaluation packets differ, so we report their errors separately.
Both measure information error and the update error defined above.

\paragraph{Losses and supervision.}
The quality and weak populations and the additive architecture with 32 coefficients are those of the generic-evidence study.
Within each population, eight procedures share one training set, one initialization, and one stream of random draws.
The training set has 8,192 objects, each with two packets of length $b$ ($b=64$ for quality, 512 for weak), and 131,072 single observations for calibration.
The validation set has 2,048 objects and 8,192 single observations.
Each update uses 128 objects and 512 single observations.
Packet sizes are drawn independently for the two sides, empty with probability $1/3$ and otherwise proportional to $1/j$ up to $b$.
All procedures run 8,000 Adam updates at learning rate $10^{-4}$, with gradient-norm clipping at 10 and a moving average of decay 0.99.
They add the same penalties $U_{\rm single}+0.1U_{\rm full}+0.001R$: variance-corrected calibration residuals of single observations and of full packets, and the root-mean-square log-evidence of single observations relative to the prior.
InfoNCE uses 127 negatives, the logistic loss uses negative weight $a=127$, and the exponential loss is scaled by $127/128$, which matches the InfoNCE score derivatives at zero scores but not the gradients elsewhere.
With \emph{sampled} supervision, both packet lengths are drawn at random.
With \emph{prefix} supervision, the loss is averaged over all prefixes of the anchor packet against a sampled length on the other side, alternating sides.
For the exponential loss, the negative term is either sampled or averaged exactly over packet lengths with the pooled-posterior identity (Proposition~\ref{prop:pooled}).
With a sampled negative term, prefix averaging affects both loss terms.
The four exponential procedures therefore do not form a factorial design.
The last two rows of Table~\ref{tab:supporting-loss} compare sampled and prefix supervision of the positive term with the negative term fixed.
We score each procedure every 1,000 updates on 16 held-out blocks with its own objective.
For every procedure, the final moving average is selected.
The 256 evaluation packets per population were drawn after selection, and every packet enters Table~\ref{tab:supporting-loss}.

\begin{table}[ht]
\centering\small
\caption{\textbf{Losses and supervision.}
Mean absolute errors (nats) at 2,048 observations for quality and 16,384 for weak, after 8,000 updates from one training set and initialization per population.
Update errors compare the posterior after the full packet with that after its first half.}
\label{tab:supporting-loss}
\begin{tabular}{@{}lrrrr@{}}
\toprule
&\multicolumn{2}{c}{Quality}&\multicolumn{2}{c}{Weak}\\
Procedure & Information & Update & Information & Update\\
\midrule
 InfoNCE, sampled & 0.969 & 0.449 & 0.257 & 0.761 \\
InfoNCE, prefixes & 0.720 & 0.233 & 0.302 & 0.771 \\
Sigmoid ($a=127$), sampled & 0.986 & 0.278 & 0.251 & 0.769 \\
Sigmoid ($a=127$), prefixes & 0.733 & 0.559 & 0.285 & 0.865 \\
Exp., sampled / sampled & 0.983 & 0.331 & 0.271 & 0.770 \\
Exp., prefixes / sampled opposite side & 0.723 & 0.229 & 0.266 & 0.809 \\
Exp., sampled / exact negative lengths & 0.968 & 0.365 & 0.284 & 0.789 \\
Exp., prefixes / exact negative lengths & 0.723 & 0.285 & 0.289 & 0.857 \\
\bottomrule
\end{tabular}
\end{table}

On quality, prefix supervision reduces the information error from 0.969 to 0.720 nats with InfoNCE, and from 0.968 to 0.723 with the exponential loss and the exact negative term.
Neither improves the weak population's long-packet information error.
A single extreme packet drives the larger update error of the logistic loss with prefixes on quality.
An independent numerical integration confirms its value.
Every objective was still improving between 7,000 and 8,000 updates.
The comparison measures performance at a fixed budget, not after convergence.
Prefix averages reuse the same observations, adding correlated supervision rather than training objects.
They also cost more computation: about three times the time per update of sampled InfoNCE on quality and sixteen times on weak.

\paragraph{Packet-size laws.}
A separate InfoNCE study fits two populations, two strong factors (concentrations 2 and 2) and weak (2 and 0.05), on two independent training sets with two initializations each.
Each training set has 8,192 objects with two packets of length 512 and 65,536 single observations.
The architecture concatenates two generic branches of 32 features, each reading all observation and latent coordinates.
The branches are not given the true latent factors.
Each side of a training pair is empty with probability $1/3$ and otherwise has size 512, a size uniform on $1,\ldots,512$, or a log-uniform size.
The weak population also uses an equal mixture of log-uniform sizes and sizes uniform on 257--512.
Negatives pool all sizes.
Under every law, training uses one InfoNCE term and the penalties above, and both full packets of 512 are encoded and calibrated at every update.
This fixes the work per update while allowing the number of observations entering the loss to vary.
Each update uses 128 objects and 2,048 single observations.
Adam runs for 24,000 updates at learning rate $3\times10^{-4}$, reduced to $10^{-4}$ after 4,000, with a moving average of decay 0.99.
The fixed size is an empirical control; it lacks the range of packet sizes that the theory assumes.
We select among the moving averages saved every 2,000 updates by a common held-out InfoNCE loss with sizes uniform up to 512, on 64 blocks of 128 objects and 2,048 single observations.
We keep the minimizer even when candidates are close.
Evaluation uses 256 nested packets per population, drawn after selection and shared by all fits.
Table~\ref{tab:supporting-replication} averages the four fits' errors within each packet and then over packets.
The ranges across fits describe variation over training sets and initializations rather than confidence intervals.

\begin{table}[ht]
\centering\small
\caption{\textbf{Packet-size laws.}
Mean absolute errors (nats) at 16,384 observations over the four fits selected by held-out loss; update errors compare 8,192 with 16,384 observations.
Selected updates (thousands) list training set 0, both initializations, then training set 1.}
\label{tab:supporting-replication}
\begin{tabular}{@{}llrrrr@{}}
\toprule
Population & Law & Selected (k) & Information & Range & Update\\
\midrule
 Two strong & Fixed & 24, 22, 22, 22 & 1.155 & 1.096--1.221 & 0.296 \\
Two strong & Uniform & 18, 22, 24, 22 & 0.788 & 0.636--0.952 & 0.291 \\
Two strong & Log-uniform & 22, 24, 24, 24 & 0.273 & 0.197--0.400 & 0.234 \\
\midrule
Weak & Fixed & 24, 24, 24, 24 & 0.325 & 0.286--0.358 & 0.306 \\
Weak & Uniform & 24, 24, 24, 24 & 0.342 & 0.296--0.363 & 0.410 \\
Weak & Log-uniform & 24, 24, 24, 24 & 0.234 & 0.188--0.271 & 0.608 \\
Weak & Mixture & 24, 24, 24, 24 & 0.325 & 0.257--0.359 & 0.425 \\
\bottomrule
\end{tabular}
\end{table}

With two strong factors, the information error is 1.155, 0.788, and 0.273 nats for fixed, uniform, and log-uniform sizes, and the log-uniform advantage holds in each of the four fits.
On weak, log-uniform sizes give the smallest information error but the largest update error, and the mixture does not improve information.
Accuracy of the reported level and of posterior updates can therefore diverge.
\section{Single-cell RNA-seq: protocol}\label{app:rnaseq}

\paragraph{Data and simulator.}
We used annotated cells from healthy donors in the colon atlas of \citet{smillie2019}, restricted to six types: enterocytes, goblet cells, follicular B cells, CD8$^+$ lamina-propria T cells, activated CD4$^+$ T cells, and CD69$^+$ mast cells.
For each type, we fitted the simulator to 250 cells from eight training donors and held out cells from the same and two further donors for simulator checks.
We chose the gene panel on fitting cells only.
It contains the 48 genes of highest pooled relative abundance and the 8 genes per type with the largest enrichment score $f_{kg}\log(f_{kg}/m_g)$, padded to 96 genes by abundance.
Here $f_{kg}$ is the gene's fraction of molecules in type $k$ and $m_g$ its pooled fraction.
All other genes form one category, so each molecule takes one of 97 values; that category holds 44.6\% of fitting molecules.
For each type, the Dirichlet--multinomial concentration $\alpha_k\in(0,\infty)^{97}$ maximizes the marginal likelihood of the 250 cells' full counts.
The simulator mixes the six components with equal weights, which are not prevalence estimates.
For each cell, we draw a type, a profile $p\sim\mathrm{Dir}(\alpha_k)$, and independent molecules from $p$.
Given counts $c$, the posterior over profiles is $\sum_kw_k(c)\,\mathrm{Dir}(\alpha_k+c)$ with $w_k(c)\propto B(\alpha_k+c)/B(\alpha_k)$, so true information $\Istar(c)=\sum_kw_k[\log(6w_k)+\KL(\mathrm{Dir}(\alpha_k+c)\|\mathrm{Dir}(\alpha_k))]$ is exact.
On new donors, the simulator predicts held-out molecules at 2.552 nats per molecule, slightly worse than a gamma--Poisson alternative at 2.537.
Its clusters are cleaner than real ones, and fitting uses type labels.
All results are conditional on this simulator.

\paragraph{Evaluation cells.}
The representation and information analyses use 1,024 simulated cells, each with a nested series of molecules: deeper observations add new molecules from the same profile.
The saved series has depths 1, 16, 64, 256, 512, 1,024, 2,048, and 4,096, and the figures use 1, 16, 64, 256, 1,024, and 4,096, plus a constructed 4-molecule state.
For the trajectory maps, a 4-molecule state adds to each cell's single molecule 3 molecules drawn without replacement from the 15 it gains between depths 1 and 16.
Conditional independence gives this subset the law of the cell's next three molecules.
It remains nested between the 1- and 16-molecule states.

\paragraph{Encoders.}
The encoder uses $\Z=\R^{128}$ with $P_0=\mathcal N(0,I)$ and works in prior-quantile coordinates $v_j=\Phi(z_j)\in(0,1)$.
Each category has a $128\times12$ array of knot values, and a cell's log-evidence in coordinate $j$ is the piecewise-linear interpolant of $\sum_gc_gW_{g,j}$ on 12 equally spaced knots.
Overlaps are exact sums of interval integrals over the full prior (148,992 parameters).
We train it by symmetric InfoNCE over 256 cells per batch.
Left and right packet sizes are drawn independently, each uniform on $1,\ldots,1{,}024$ or log-uniform (probability proportional to $1/n$) with probability one half, and replaced by the empty packet with probability $1/16$.
Optimization uses AdamW (learning rate $3\times10^{-4}$, 200 warm-up updates, weight decay $10^{-4}$), gradient clipping at norm one, and an exponential moving average with decay 0.995.
We trained three encoders (seeds 11, 22, 33) for 200,000 updates.
Held-out InfoNCE on fresh cells, compared over the trained and moving-average states every 5,000 updates, selected the moving-average states at 185,000 (seed 11) and 200,000 updates (seeds 22, 33).
The selection uses no types, profiles, or information.
Training ran on one NVIDIA H100 GPU.
Figure~\ref{fig:rnaseq}c and the corresponding per-cell error range use the encoder trained with seed 11.

\paragraph{Neighbors and maps.}
For each depth, the 15 nearest other cells are ranked by learned log-overlap $\log\rhat$ (spline encoders), or by Euclidean distance for posterior means and the count baselines, with uniform averaging over ties at the boundary.
Table~\ref{tab:purity} lists all scores.
Both count baselines use 30-component PCA on standardized features.
PCA is fitted on packets replayed from the spline encoder's training stream.
Log-count PCA uses $\log(1+10^4c/n)$, as in standard pipelines \citep{wolf2018scanpy}, and relative-expression PCA uses $c/n$.
Both shared maps use only the six displayed depths: 1, 4, 16, 64, 256, and 1,024 molecules.
For the overlap map, we run UMAP \citep{mcinnes2018umap} (30 neighbors, minimum distance 0.15, 500 epochs, seed 42) on a graph that links each unique count vector to its 29 highest-overlap other vectors across these depths.
Edge distances are $1+(s_{\max}-s)/h$, where $s_{\max}$ is the vector's largest log-overlap and $h$ the gap to its 29th.
UMAP's adaptive bandwidths make the resulting affinity an increasing function of log-overlap within each row.
The PCA map uses the same settings with Euclidean distances.
We align it to the overlap map by orthogonal Procrustes with scaling, preserving neighbor rankings.
At one molecule, cells whose molecule comes from the same gene have identical posteriors and coincide in both maps.
The six tracked cells are one per type, drawn with a fixed seed before the maps were inspected.
Maps fitted separately at each depth give the same qualitative comparison, with same-type fractions in two dimensions within seven points of the pre-projection values.

\begin{table}[ht]
\centering\small
\caption{\textbf{Same-type fraction (\%) among 15 nearest neighbors at fixed depth.}
Chance is 16.7\%. The encoders were trained on packets of at most 1,024 molecules.}
\label{tab:purity}
\begin{tabular}{@{}lrrrrrrr@{}}
\toprule
Molecules & 1 & 4 & 16 & 64 & 256 & 1,024 & 4,096 \\
\midrule
 Overlap matching (spline, 3 seeds) & 25.0 & 40.2 & 61.2 & 79.7 & 91.6 & 93.0 & 91.4 \\
Posterior means, Euclidean (3 seeds) & 22.2 & 34.3 & 47.7 & 58.9 & 55.5 & 43.4 & 38.6 \\
Relative-expression PCA & 22.3 & 30.1 & 46.8 & 69.6 & 87.7 & 95.3 & 97.5 \\
Log-count PCA & 22.6 & 32.6 & 47.7 & 67.6 & 85.1 & 94.5 & 98.6 \\
\bottomrule
\end{tabular}
\end{table}

\paragraph{Cross-depth representation.}
In the shared graph, 52\% of a 16-molecule cell's neighbors are cells at 1,024 molecules.
For 52\% of cells, their own 1,024-molecule version is among these neighbors.
Relative-expression PCA gives 24\% and 18\%, respectively.
The tested log-count representation drifts with depth: between 16 and 4,096 molecules, each type's centroid moves by 1.35 times the mean distance between type centroids, against 0.12 for relative expression.
The shared maps trace trajectories with deeper cells helping position shallower ones.
Fixed-depth neighbor scores are evaluated separately before projection.

\paragraph{Information diagnostics.}
The depth-only oracle comparator reports the median true information at each depth.
Its mean absolute errors are 1.12, 2.75, and 11.87 nats at 16, 64, and 1,024 molecules.
It is a diagnostic with access to ground truth, not a fitted baseline.
For the theoretical comparison in Section~\ref{sec:rnaseq}, we evaluate Theorem~\ref{thm:finite-alphabet} with $b=1{,}024$ and $d=97$, minimizing the bound over $k$.
The lack of a density floor is visible in simulated profiles: each of 20,000 cells has some gene probability below $10^{-12}$ times its population average.

\paragraph{Allocation.}
Each of 32 cohorts contains 32 simulated cells with their own type, profile, and stream of 32,272 molecules.
Every cell starts with 16 molecules.
At each step one molecule is revealed from one cell, chosen by the policy, until the cohort's average depth reaches the target.
All policies reveal prefixes of the same molecule streams.
Uniform sequencing is round-robin.
The learned policy scores a cell with counts $c$ by $\sum_g\hat w_g(c)\,[\Ihat(c+e_g)-\Ihat(c)]$, where $\hat w(c)$ is a predictor's distribution of the cell's next molecule and $\Ihat$ is the encoder's reported information.
The predictor is a multilayer perceptron with two hidden layers of 256 units, applied to the posterior mass of each of the 11 knot intervals in every coordinate and to log depth.
With the encoder frozen, we train the predictor for 20,000 updates on batches of 256 cells, using the same optimizer, moving average, empty-packet probability ($1/16$), and uniform/log-uniform packet-size mixture as the encoder, extended to 4,096 molecules.
Targets are molecules from another packet of the same cell, weighted per target molecule in both directions.
Held-out per-molecule log-loss selects among trained and moving-average states saved every 1,000 updates.
The 5,000-update predictor is the best held-out state within the first 5,000 updates.
At an average of 128 molecules, this shorter training gives 0.84 nats per cell over uniform sequencing, against 0.99 after 20,000 updates.
The oracle greedy policy scores cells by the exact expected one-molecule information gain under the simulator.
Outcomes are true information, averaged over cells.
For each cohort, we average over the policies of the three encoder seeds and subtract the uniform outcome.
Intervals are paired $t$ intervals over the 32 cohorts (Table~\ref{tab:allocation}).
The oracle is greedy and need not give globally optimal allocation.
Intervals quantify simulation uncertainty conditional on the simulator and fitted policies.
They exclude biological uncertainty and variability from refitting the simulator.
Under the 20,000-update predictor, cell depths at the largest budget range from 196 to 2,845 molecules.
About 61\% of cells receive less information than under uniform sequencing while the cohort total increases.
For the three seeds, 631, 629 and 606 of the 1,024 cells end with less true information than under uniform sequencing.
With exact next-molecule probabilities in place of the predictor, the same score would gain 1.17 nats per cell at 128 molecules.
A policy using the predicted posterior-to-posterior KL instead of the increment in reported information performs poorly at long budgets (0.71 nats per cell below uniform at 1,024 molecules), consistent with the encoder's less accurate posterior updates.

\paragraph{The increment score and expected information gain.}
Calibrated evidence implies the next-observation predictive law $\hat p(\dd x\mid A)=\rhat(A,\{x\})M(\dd x)$, where $\rhat(A,\{x\})=\int\qhat_Ag_z(x)\,\dd P_0$.
Its posteriors form a martingale: $\int\Pihat_{A\uplus\{x\}}\,\hat p(\dd x\mid A)=\int\qhat_A(z)g_z(x)P_0(\dd z)M(\dd x)=\Pihat_A$, using $\int g_z\,\dd M=1$.
For any mixture $Q=\int Q_x\,\hat p(\dd x)$, $\int\KL(Q_x\|P_0)\,\hat p(\dd x)=\int\KL(Q_x\|Q)\,\hat p(\dd x)+\KL(Q\|P_0)$.
With $Q_x=\Pihat_{A\uplus\{x\}}$ this gives $\E_{\hat p}[\Ihat(A\uplus\{x\})]-\Ihat(A)=\E_{\hat p}\KL(\Pihat_{A\uplus\{x\}}\|\Pihat_A)$, the model's expected information gain from one more observation.
The allocation policy evaluates the left side with a separately trained predictor instead of $\hat p$.
For spline evidence, $\hat p$ has a closed form after normalizing each category's evidence to satisfy $\int g_z(x)P_0(\dd z)=1$.
Here $M$ is the population category frequency.
We renormalize the predictive law over the 97 categories.
The policy that uses $\hat p$ gains 0.14 and 0.21 nats per cell at 32 and 64 molecules but loses 0.90 at 1,024.
On held-out packets, its excess log-loss over the true predictive law is 0.031 nats per molecule, against 0.006 for the predictor, which is comparable to what one molecule reveals at these depths.
The comparison with the predictor needs no labels: $\hat p$ predicts the molecules of another packet of the same cell 0.011--0.035 nats per molecule worse, depending on the seed.

\begin{table}[ht]
\centering\small
\caption{\textbf{Information gain over uniform sequencing} (nats per cell, mean and paired 95\% interval over 32 cohorts).}
\label{tab:allocation}
\begin{tabular}{@{}rrlll@{}}
\toprule
Average depth & Uniform & Predictor, 20k updates & Predictor, 5k updates & Oracle greedy \\
\midrule
 32 & 4.30 & 0.49 [0.42, 0.56] & 0.45 [0.38, 0.51] & 0.88 [0.79, 0.96] \\
64 & 7.05 & 0.90 [0.78, 1.03] & 0.81 [0.70, 0.92] & 1.48 [1.31, 1.65] \\
128 & 11.71 & 0.99 [0.82, 1.16] & 0.84 [0.70, 0.97] & 1.66 [1.46, 1.87] \\
256 & 19.29 & 0.80 [0.69, 0.91] & 0.66 [0.56, 0.76] & 1.39 [1.24, 1.54] \\
512 & 30.79 & 0.56 [0.47, 0.65] & 0.41 [0.32, 0.49] & 0.86 [0.76, 0.97] \\
1,024 & 46.58 & 0.15 [0.06, 0.24] & 0.04 [-0.05, 0.12] & 0.42 [0.33, 0.50] \\
\bottomrule
\end{tabular}
\end{table}
\end{document}